\documentclass[10pt]{article} 
\usepackage[preprint]{tmlr}

\usepackage{amsmath,amsfonts,bm}

\def\eqref#1{equation~\ref{#1}}

\def\1{\bm{1}}

\DeclareMathAlphabet{\mathsfit}{\encodingdefault}{\sfdefault}{m}{sl}
\SetMathAlphabet{\mathsfit}{bold}{\encodingdefault}{\sfdefault}{bx}{n}

\usepackage{hyperref}
\usepackage{url}
\usepackage{amsmath}
\usepackage{amssymb}
\usepackage{mathtools}
\usepackage{amsthm}
\usepackage{booktabs}
\usepackage{array}
\usepackage{microtype}
\usepackage{graphicx}
\usepackage{subfigure}
\usepackage{booktabs} 
\usepackage{hyperref}
\usepackage{enumitem} 
\usepackage[table,xcdraw]{xcolor}
\usepackage{fontawesome5}
\usepackage{rotating}

\usepackage{sidecap} 

\usepackage{multirow}
\usepackage{colortbl} 

\definecolor{my_red}{HTML}{C00028}
\definecolor{my_purple}{HTML}{7674CC}
\definecolor{my_cyan}{HTML}{027D81}

\definecolor{mydarkblue}{HTML}{005353}
\definecolor{myciteblue}{HTML}{008488}
\definecolor{myddblue}{HTML}{008F94}
\definecolor{myblue}{HTML}{008F94}
\definecolor{mydarkred}{HTML}{A81A2C}
\definecolor{myred}{HTML}{C00028}
\definecolor{mydarkpurple}{HTML}{3F2C73}
\definecolor{mypurple}{HTML}{5E42A9}
\definecolor{mydarkgrey}{HTML}{2F3536}

\def\Wass#1{}
\def\corrb#1{\noindent{#1}}
\def\corrr#1{\noindent{#1}}

\def\placeholder{{\square}}

\newcommand{\gitlink}[2]{%
  \href{https://#1}{\color{mydarkgrey} [\raisebox{-0.07em}{\faGithub}\,#2]}%
  \footnote{\protect\href{https://#1}{\url{https://#1}}}%
}

\theoremstyle{plain}

\theoremstyle{definition}

\theoremstyle{remark}

\title{Recursive Structure Discovery as an Inductive Bias for Symbolic Regression}

\author{\name Wassim Tenachi \email wassim.tenachi@mila.quebec \\
      \addr D\'epartement de physique, Universit\'e de Montr\'eal \\
      Ciela - Montreal Institute for Astrophysical Data Analysis and Machine Learning \\
      Mila - Quebec Artificial Intelligence Institute
      \AND
      \name Rodrigo Ibata \email rodrigo.ibata@astro.unistra.fr \\
      \addr Universit\'e de Strasbourg, CNRS, Observatoire astronomique de Strasbourg \\
      UMR 7550, F-67000 Strasbourg, France
      \AND
      \name Alejandro Miguel Illescas Gim\'enez \email alexux4@gmail.com \\
      \addr Universit\'e de Strasbourg, CNRS, Observatoire astronomique de Strasbourg \\
      UMR 7550, F-67000 Strasbourg, France
      \AND
      \name Yashar Hezaveh \email yashar.hezaveh@mila.quebec \\
      \addr D\'epartement de physique, Universit\'e de Montr\'eal \\
      Ciela - Montreal Institute for Astrophysical Data Analysis and Machine Learning \\
      Mila - Quebec Artificial Intelligence Institute
      \AND
      \name Laurence Perreault Levasseur \email levassel@mila.quebec \\
      \addr D\'epartement de physique, Universit\'e de Montr\'eal \\
      Ciela - Montreal Institute for Astrophysical Data Analysis and Machine Learning \\
      Mila - Quebec Artificial Intelligence Institute
      \AND
      \name Pierre-Luc Bacon \email pierre-luc.bacon@mila.quebec \\
      \addr Department of Computer Science and Operations Research, Universit\'e de Montr\'eal \\
      Mila - Quebec Artificial Intelligence Institute}

\def\month{05}
\def\year{2026}
\def\openreview{\url{https://openreview.net/forum?id=cEvo02f0ZL}}

\begin{document}

\maketitle

\begin{abstract}
Symbolic regression (SR) can recover analytic laws from data, but its search space is enormous. Many scientific targets are structurally simple, for example additively or multiplicatively separable\corrr{, often inside a nonlinearity}, yet most SR pipelines do not exploit this. We introduce a recursive structure discovery step that tests for separability using accurate derivatives from a small neural model trained with second-order updates. The method decomposes $y=f(\mathbf{x})$ into a hierarchy of simpler subfunctions, which we feed to SR as a \corrr{\emph{soft}} structure prior \corrr{rather than a hard constraint, so that guidance is followed when it helps and abandoned when it misleads}. This plug-in reduces search complexity, improves interpretability, and can attach to any SR backend; here we pair it with a deep RL generator. On SRBench (Feynman, \corrr{116} equations), the structure-aware pipeline achieves state-of-the-art exact recovery \corrr{at $72.4\%$, and is the first structure-aware method to remain effective under noise, recovering $61.2\%$ at $10\%$ noise where prior separability-based approaches fall to between $0.7\%$ and $10.7\%$}.

\end{abstract}

\section{Introduction}
\label{sec:intro}

Many laws in the natural sciences exhibit modular, decomposable structure. Historical examples make this concrete: Kepler’s analysis recast astronomical observations as elliptical orbits; the ideal gas law isolates pressure, volume, and temperature in a separable relation; Lotka–Volterra models express population dynamics through interacting components. These examples suggest that useful scientific models often emerge by uncovering how variables combine through simple, interpretable structure.
Yet in practice, we rarely observe these components directly. Instead, we measure aggregate signals produced by multiple interacting processes. The scientific task is to reverse-engineer this composition: to infer the hidden modular structure that gives rise to the observations. While deep learning models excel at fitting such data, they rarely expose this kind of structure. Their internal representations are not naturally separable or composable in the way scientific laws tend to be. The challenge, then, is to develop methods that combine the flexibility of modern learning with the interpretability of modular decompositions. 

This paper addresses that gap by focusing on \emph{structure discovery} as a precursor to symbolic regression (SR). Our aim is not simply to regress an unknown function directly, but to automatically uncover its latent building blocks (additive or multiplicative separability, and compositionality through simple transformations) that have long underpinned interpretable physical models. In classical SR, the search over functional forms is combinatorial and hard. Practitioners typically mitigate this with expert-provided inductive biases about how variables interact. To make this injection of prior knowledge scalable, we propose using neural networks not as final predictors but as instruments to expose structural patterns (separability and simple compositions) and pass these constraints to SR.
The discovered hierarchy then constrains the SR search space, guiding it toward candidate expressions that are both accurate and human-readable. \corrr{Crucially, we inject this hierarchy as a \emph{soft} inductive bias rather than a hard decomposition: guidance is followed when it helps and abandoned when it misleads, so an incorrect structure costs search efficiency rather than causing failure.} In this way, our approach integrates the predictive power of modern machine learning with the interpretability of symbolic modeling, making SR more tractable while staying faithful to the organizing principles of scientific equations.

\textbf{Unveiling graph structure in data}
To address this challenge, we propose a neural network framework that explicitly discovers hierarchical structures in science datasets. \corrb{Given a dataset $\{\mathbf{x},y\}$ and an underlying function $f$ such that $y = f(\mathbf{x})$,} our approach identifies two fundamental decomposition patterns: (1) additive/multiplicative separability \corrb{-- e.g., that the target can be modeled as $y = f_1(\mathbf{x}_1) + f_2(\mathbf{x}_2)$ for subsets ${\mathbf{x}_1, \mathbf{x}_2} \subset \mathbf{x}$} and (2) compositionality through nonlinear unary functions (e.g., $\frac{1}{\placeholder}, \placeholder^2, \sqrt{\placeholder}, \exp, \log, \cos$ ...) \corrb{-- e.g. $y=\sqrt{f_1(\mathbf{x_1})+f_2(\mathbf{x_2})}$}. 
These patterns form the natural building blocks of analytical physical representations. \corrr{A property we treat as equally important is what the detector does when no such pattern is present: our criteria are derived from exact derivative identities rather than heuristics, which makes them conservative by construction---structure is reported only when the data support it, and the absence of a detection is itself a reliable signal.} Given a function $f: \mathbb{R}^{n_x} \rightarrow \mathbb{R}$, we decompose it into a tree of sub-models $\{f_i\}_{i=1}^N$, each operating on distinct input subsets. We then represent the target function as $f = \Phi \circ (f_1, \dots, f_N)$, where the composition function $\Phi$ hierarchically combines sub-models through either elementary operations ($+$, $\times$) or nonlinear transformations. 
The resulting tree -- composed of neural sub-models and symbolic functions -- is already more interpretable than a monolithic network, yet its interpretability can be further enhanced.

\textbf{Symbolic Regression (SR)}
We use the extracted hierarchical structure to directly inform a symbolic regression (SR) process, which infers an analytical form for $f$ from data $(\mathbf{x}, y)$. The goal here is to find a sequence of mathematical operators (e.g., $+$, $\times$, $\sin$, $\exp$ ...), input variables and free constants such that the given function is approximated as well as possible. This combinatorial search is NP-hard \citep{srisnphard}, \corrr{making prior knowledge of the data's structure---separability in particular---critical for efficiency.} Our work bridges this gap by automatically detecting and exploiting such structure.

In \S\ref{subsec:related_works}, we contextualize our contributions within existing literature on SR and structural decomposition.

\newcommand{\gcheck}{\textcolor{black}{\checkmark}}
\begin{table*}[]
\begin{center} 
\resizebox{0.9\textwidth}{!}{
\begin{tabular}{cl|cccccc}
\rowcolor[HTML]{EFEFEF} 
                                                                                                                              &                               & \textbf{Ours}    & {uDSR}  & {PhySO} & {AIF}   & {uDSR-A} & {DSR}   \\ \hline
\cellcolor[HTML]{EFEFEF}                                                                                                      & RL-based SR                   & \gcheck          & \gcheck & \gcheck &         & \gcheck  & \gcheck \\
\rowcolor[HTML]{EFEFEF} 
\multicolumn{1}{l}{\cellcolor[HTML]{EFEFEF}}                                                                                  & Large Scale Pre-training      &                  & \gcheck &         &         &          &         \\
\multicolumn{1}{l}{\cellcolor[HTML]{EFEFEF}}                                                                                  & Genetic Programming           &                  & \gcheck &         &         &          &         \\
\rowcolor[HTML]{EFEFEF} 
                                                                                                                              & Dimensional Analysis          & \gcheck          &         & \gcheck & \gcheck &          &         \\ \hline
\cellcolor[HTML]{EFEFEF}                                                                                                      & Additive Separability         & \gcheck          & \gcheck &         & \gcheck & \gcheck  &         \\
\rowcolor[HTML]{EFEFEF} 
\cellcolor[HTML]{EFEFEF}                                                                                                      & Multiplicative Separability   & \gcheck          &         &         &         &          &         \\
\cellcolor[HTML]{EFEFEF}                                                                                                      & Nested Separability Detection & \gcheck          &         &         &         &          &         \\
\rowcolor[HTML]{EFEFEF} 
\multirow{-4}{*}{\cellcolor[HTML]{EFEFEF}\begin{tabular}[c]{@{}c@{}}Derivative-\\ based\\ Structure \\ Analysis\end{tabular}} & Structural Prior Guidance     & \gcheck          &         &         &         &          &         \\ \hline
\multicolumn{2}{l|}{Recovery, noiseless}                                                                                                                      & \textbf{72.4 \%} & 68.9 \% & 58.4 \% & 54.8 \% & 50.2 \%  & 42.5 \% \\
\multicolumn{2}{l|}{Recovery, 10\% noise}                                                                                                                     & \textbf{61.2 \%} & 10.7 \% & 53.4 \% & 0.7 \%  & --       & 16.8 \%
\end{tabular}
}
\end{center}
\caption{\corrb{\textbf{Overview of structural analysis features supported by our method compared to existing SR frameworks.} Our approach uniquely combines derivative-based separability detection, nested decomposition, dimensional analysis, and a structural prior, leading to the highest score on the Feynman benchmark \corrr{under both noisy and noiseless conditions}. uDSR-A denotes an ablation of uDSR containing only the DSR and AIF components. Baseline results from \citep{SRBench, uDSR_DSRbased, PhySO_ApJ}}}
\label{table:contribution}
\end{table*}

\subsection{Related Works \& Contribution}
\label{subsec:related_works}

\textbf{Traditional SR Methods} 
SR has historically relied on genetic programming (GP), emulating natural evolution to explore equation spaces. This approach underpins frameworks like \texttt{Eureqa}~\citep{EureqaPaper2009}, \texttt{PySR}~\citep{PySR}, and others~\citep{gplearn, FEAT, OPERON, GP_GOMEA}.

\textbf{Deep Learning-Based SR} 
Recent advances employ neural networks for SR through two dominant approaches: (1) \corrb{large-scale pre-training of} generative transformer models to map datasets to corresponding equations~\citep{Kamienny_EndToEndSR, Lalande_SR, Biggio_EndToEndSR, NeSymReS_EndToEndSR}, and (2) deep reinforcement learning (RL) where networks iteratively generate and refine equations via policy gradient methods, as in \texttt{DSR}~\citep{PetersenDSR, SR_PG_improvements} and \texttt{PhySO}~\citep{PhySO_ApJ, physo_classsr}. Our work extends the second paradigm, utilizing its inherent flexibility to incorporate structural priors as an inductive bias and per-submodel length constraints.

\textbf{Neuro-Symbolic Approaches} 
Alternative approaches embed symbolic operations (e.g., $\frac{1}{\placeholder}$, $\placeholder^2$, $\exp$ ...) within compact neural architectures, enforcing sparsity to recover interpretable equations~\citep{nestedsindy, ParFam, Martius_SymbolsInNN, Sindy_SymbolsInNN, EQL_SymbolsInNN}. While these approaches similarly incorporate nonlinearities, our approach differs by first hierarchically composing sub-models without explicit sparsity constraints, and only then applying symbolic regression to them.

\begin{figure*}[t]
\begin{center}  
\includegraphics[angle=0, clip, width=0.8\textwidth]{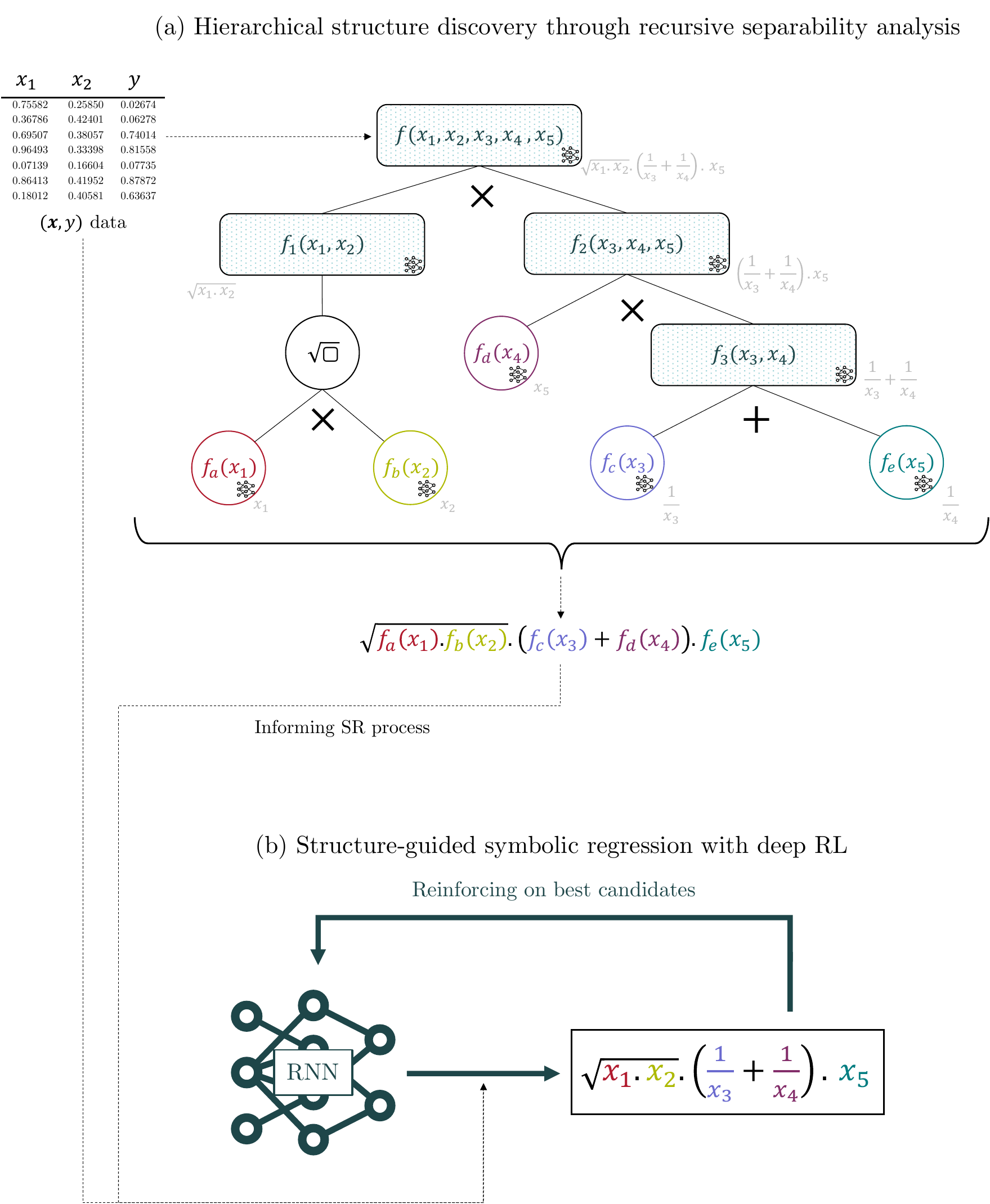}
\end{center}
\caption{\textbf{Structure-Aware Symbolic Regression.} 
(a) Automated decomposition of an intricate dataset $(\mathbf{x},y)$ into an interpretable tree structure composed of neural models through recursive detection of additive/multiplicative separabilities, including those nested within nonlinear operations. (b) Structure-informed inference where the discovered hierarchy guides SR through a prior, enabling exact recovery of the ground-truth equation via deep RL.}
\label{fig:physo_struct_workflow}
\end{figure*}

\textbf{Separability Detection} 
Prior work on separability-leveraging SR includes \texttt{AIF}~\citep{AIFeynman, AIFeynman2} and its RL hybrid \texttt{uDSR}~\citep{uDSR_DSRbased}\footnote{\corrb{In addition to combining RL-based SR and \texttt{AIF}, \texttt{uDSR} also integrates large-scale pre-training and a genetic programming approach.}}. 
\corrb{These approaches are primarily focused on detecting additive separability and are limited in handling the full range of structures, specifically:}
\begin{enumerate}
\item \corrb{They cannot detect separabilities nested in nonlinear functions (e.g., $f(\mathbf{x}) = g(f_1(\mathbf{x}_1) + f_2(\mathbf{x}_2))$ where $g$ is a nonlinearity).}
\item \corrb{Although these approaches employ a heuristic scheme for multiplicative separability, this method lacks a robust foundation in derivative properties and consequently yields poor performance (the method and its limitations are documented in Appendix \ref{app:aif_mul_sep}).}
\end{enumerate}
\corrb{Our method addresses these limitations by introducing a robust, derivative-based detection scheme for both additive and multiplicative separability. This rigorous foundation, coupled with the ability to test for separability under common non-linear transformations, enables a fully recursive decomposition of complex functions into a reliable hierarchical structure.} \corrr{Combined with accurate derivative estimates, this also yields detection that remains reliable under noise, where prior separability-based approaches degrade by one to two orders of magnitude.}

\textbf{Gradient Estimation} 
Accurate separability detection requires precise gradient estimation. While derivative-constrained training is well-studied in physics-informed neural networks (PINNs)~\citep{PINNs} and Sobolev training~\citep{SobolevTraining}, few works address derivative estimation from data alone. We address this by employing \texttt{NestyNet}, a compact neural architecture designed for high-fidelity derivative computation from potentially noisy observations.

\corrb{We summarize shared components between our method and closely related SR frameworks, alongside our key contributions, in Table \ref{table:contribution}.} Sections ~\ref{sec:method}--\ref{sec:ccl} detail our methodology, results, and conclusions respectively.

\section{Method}
\label{sec:method}

As shown on Figure~\ref{fig:physo_struct_workflow}, our framework operates in two main stages:

\begin{enumerate}[label=(\alph*)]
    \item We first model a dataset $\{\mathbf{x},y\}$ by recursively detecting separabilities in the input variables and organizing them into a tree of compact neural networks. This produces a neuro-symbolic structure that is more interpretable than a monolithic network, though no symbolic regression is applied at this stage making it compatible with any SR algorithm.  
    
    \item The resulting structure—initially composed of black-box subnetworks—is then converted into a symbolic expression through RL-based SR, which leverages the discovered hierarchy as a structural prior to guide the search.  
    
\end{enumerate}

In practice, we employ \texttt{NestyNet} as a high-fidelity function emulator (Section~\ref{subsec:nestynet}), taking advantage of its precise derivative estimates to recursively detect additive and multiplicative separabilities, including those nested within nonlinear functions (Section~\ref{subsec:sep}). The resulting interpretable graph of sub-functions informs a deep RL-based SR process through structural priors (Section~\ref{subsec:SR}), focusing the search on analytically plausible expressions consistent with the discovered hierarchy.

\subsection{Derivatives emulator}
\label{subsec:nestynet}

\textbf{Learning Precise Derivatives} 
To detect separabilities, we require an emulator $f$ that not only fits the data $(\mathbf{x}, y) \in \mathbb{R}^{n_x \times n_y}$ accurately but also yields reliable first- and second-order derivatives, $\partial f/\partial \mathbf{x}$ and $\partial^2 f/\partial \mathbf{x}^2$. 
For this purpose, we employ \texttt{NestyNet}
—a shallow neural module whose instances can be composed in a tree structure to emulate functions and their derivatives \corrb{-- the key component enabling derivative-based separability detection}. Its strong regularization comes from an extremely compact parameterization (around $\sim 100$ parameters), which reduces overfitting. This compactness is enabled by the Levenberg–Marquardt (LM) optimizer~\citep{lm_levenberg, lm_marquardt}, which leverages full Jacobian propagation—computing derivatives for each data point with respect to (w.r.t.) input variables or model parameters—throughout the architecture, rather than relying solely on gradients. In this work, we restrict attention to problems with arbitrary input dimension $n_x$, but scalar output $n_y = 1$.

\textbf{\texttt{NestyNet} Layer} A single \texttt{NestyNet} layer is defined as:
\begin{equation}
    y = a \,\log\!\big(1 + \exp(K\mathbf{x} + b)\big),
\end{equation}
where $K \in \mathbb{R}^{h \times n_x}$ is a weight matrix, $b \in \mathbb{R}^h$ a bias vector, and $a \in \mathbb{R}^{n_y \times h}$ a scaling matrix. The set of trainable parameters is $\theta = \{K, b, a\} = \{\theta_i\}_{i<{n_\text{params}}}$.  

This parametrization admits closed-form expressions for both the Jacobian and Hessian w.r.t. the inputs. Denoting by $\sigma(\cdot)$ the logistic sigmoid and by $\sigma'(\cdot) = \sigma(\cdot)\,(1 - \sigma(\cdot))$ its derivative:
\begin{align}
    \nabla_{\mathbf{x}} y &= K^\top \!\left(a \,\sigma(K\mathbf{x} + b)\right), \\
    \frac{\partial^2 y}{\partial x_i \,\partial x_j} &= K^\top \!\left(a \,\sigma'(K\mathbf{x} + b)\right) K.
\end{align}

In addition, derivatives w.r.t. the model parameters $\{K, b, a\}$ (given in Appendix \ref{app:composite_fmls}) can also trivially be written in closed form which enables LM optimization.

\begin{figure}
\begin{center}
\includegraphics[angle=0, clip, width=0.9\hsize]{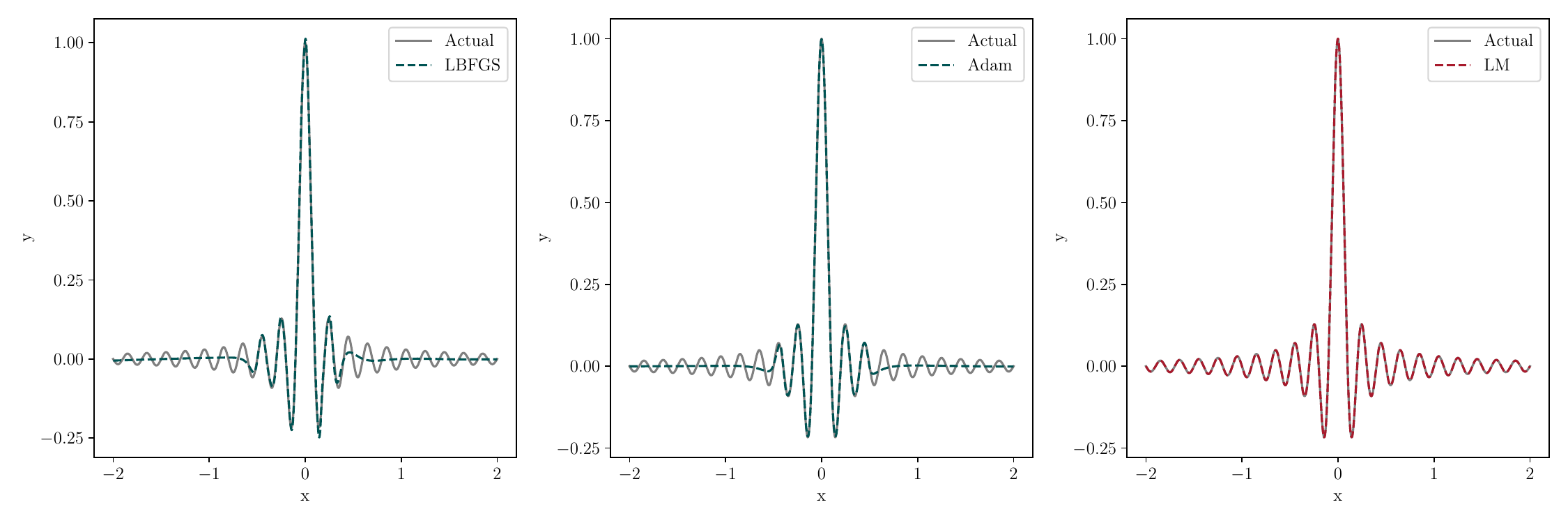}
\caption{\textbf{Second-order optimization advantage on compact parametrizations.}  
Training dynamics of a \texttt{NestyNet} layer with $272$ parameters under different optimization strategies. The Levenberg–Marquardt (LM) method outperforms both \texttt{Adam} (first-order) and \texttt{L-BFGS} \citep{LBFGS} (quasi-Newton) in convergence speed and final accuracy, especially on subtle features.}
\label{fig:LM_better}
\end{center}
\end{figure}

\textbf{Levenberg-Marquardt (LM) Optimization} 
While the universal approximation theorem \citep{UniversalApproxTheorem} guarantees that this shallow architecture can represent any smooth function given sufficient width $h$, traditional gradient descent approaches---which rely on minimizing a scalar loss function $\mathcal{L}(\theta) = \sum\limits_{k<n_\text{samples}} (y^{\langle k \rangle} - f(x^{\langle k \rangle},\theta))^2$ via partial derivatives $\nabla_\theta \mathcal{L} = (\partial \mathcal{L}/\partial \theta_1, \ldots, \partial \mathcal{L}/\partial \theta_M)$---prove impractical for complex tasks with optimizers like \texttt{Adam} \citep{adam_optimizer} or \texttt{SGD} \citep{sgd}. This limitation motivated the development of deep architectures \citep{LeCunDeepLearning}. We instead employ the LM algorithm. The method computes the Jacobian matrix $J_{kj} = \partial f(x^{\langle k \rangle} )/\partial \theta_j$ (across samples : $k<n_\text{samples}$ and model parameters : $j<n_\text{params}$) and approximates the explicit Hessian as $J^\top J$, then solves the linear system $(J^\top J + \lambda I) \Delta \theta = J^\top (y - f(x,\theta))$ for parameter updates. Unlike first-order methods (e.g., SGD) that only estimate descent directions, this approach directly computes parameter updates $\Delta \theta$ to minimize $\chi^2$ by combining gradient and curvature information. 

\begin{figure}[h]
\begin{center}
\includegraphics[angle=0, clip, width=0.7\textwidth]{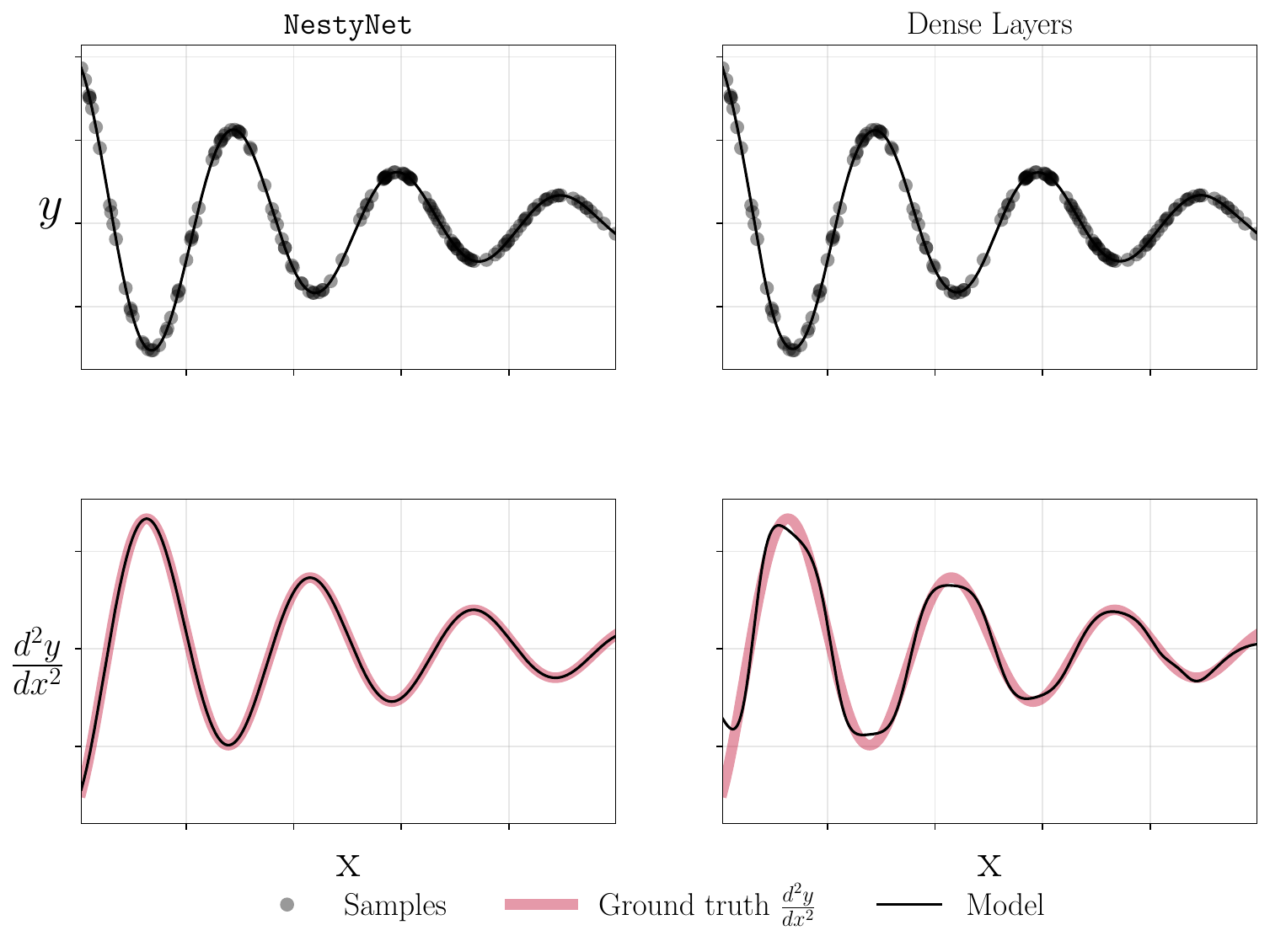}
\caption{\textbf{\texttt{NestyNet} vs. dense layers: derivative accuracy.}  
Comparison of fit quality and input derivatives between the compact \texttt{NestyNet} ($272$ parameters) trained with LM and a standard dense network ($3811$ parameters). For fairness, each model was configured with the minimal number of parameters needed to reach test set $R^2 > 0.999$.}
\label{fig:nesty_dho}
\end{center}
\end{figure}

As shown in Figure~\ref{fig:LM_better}, this second-order optimization captures fine-scale data variations more accurately, even for compact models \citep{LM_summary}. Furthermore, Figure~\ref{fig:nesty_dho} illustrates that, due to its strong regularization via an extremely compact parameterization enabled by LM optimization, the \texttt{NestyNet} yields significantly more accurate derivatives w.r.t. input variables than a standard multilayer perceptron.

\textbf{Composite Model} Our goal is to detect and model separabilities in data. To this end, we construct a tree composed of multiple \texttt{NestyNet} layers $\{f_i\}_{i=1}^N$, each operating on distinct subsets of the input. The target function is modeled as : $f = \Phi \circ (f_1, \dots, f_N)$.
Where the composition function $\Phi$ hierarchically combines submodels through either elementary operations ($+$, $\times$) or nonlinear transformations. This structure is illustrated in Panel a of Figure~\ref{fig:physo_struct_workflow}. \corrb{In practice, the composite model is initialized with a single \texttt{NestyNet} layer acting on all input variables. If a separability is detected, this layer is replaced by two new layers operating on the corresponding variable subsets, joined by the appropriate composition operator: addition for additive separability, multiplication for multiplicative separability, or a nonlinear wrapper when the separability is nested inside a transformation. This procedure is then applied recursively to each new sub-layer until no further separabilities are found, yielding a full tree structure.}

To evaluate and train such a tree using the LM optimizer, we must propagate several key differential quantities. Consider any node $f_v \in \{f_i\}_{i=1}^N$. If $f$ has two children, $f_{v_1}$ and $f_{v_2}$, combined via a binary operation $f_v = g(f_{v_1}, f_{v_2})$, $g$ can be either addition ($f_v = f_{v_1} + f_{v_2}$) or multiplication ($f_v = f_{v_1} . f_{v_2}$). If $f_v$ has a single child, $f_{v_1}$, it is of the form $f_v = g(f_{v_1})$, where $g$ is a nonlinear transformation. For each node, we propagate (i) full Jacobians and Hessians w.r.t. inputs, (ii) Jacobians w.r.t. model parameters, (iii) Jacobian- and vector–Jacobian products, and (iv) the diagonal of $J^\top J$ w.r.t. parameters; closed-form propagation rules for unary operations \corrb{such as} $g \in \{+, \times, \placeholder^{-1}, \placeholder^2, \sqrt{\placeholder}, \exp(\placeholder), \log(\placeholder), \cos(\placeholder)\}$ are given in Appendix~\ref{app:composite_fmls}.

\textbf{Fitting}
Details of the \texttt{NestyNet} \corrb{composite} fitting procedure and hyper-parameters are given in Appendix \ref{app:nesty_fit}.

\subsection{Separability Detection}
\label{subsec:sep}

Given a dataset \((\mathbf{x},y)\), we first train an instance \(f\) of the regularized \texttt{NestyNet} layer (described above) to model the data. This provides access to high-fidelity derivatives w.r.t. the input variables \(\mathbf{x}\) which we examine in inference mode.  

\textbf{Additive separability}
We detect additive separability by testing whether our emulator $f$ decomposes into sub-functions \( f_1 \) and \( f_2 \) operating on different input subsets \( \mathbf{x}_1 \) and \( \mathbf{x}_2 \), satisfying \( y = f_1(\mathbf{x}_1) + f_2(\mathbf{x}_2) \). In this case, the mixed second-order partial derivatives vanish, i.e., \( \frac{\partial^2 y}{\partial x_i \partial x_j} = 0 \) for \( i \neq j \). To verify separability between a variable pair \( (x_i, x_j) \), we therefore evaluate the condition:
\begin{equation}
    \text{med}\left(\left|\frac{\partial^2 y}{\partial x_i \partial x_j}\right|\right) < \epsilon_{\text{add}}
\end{equation}

Where \( \epsilon_{\text{add}} \) is an empirically determined threshold for negligible interactions (with $\text{med}$ denoting the median operation across sample points). This test is applied across variable pairs and input partitions, when multiple valid separations exist, we select the configuration minimizing \( \dim(\mathbf{x}_2) \) to prioritize the most interpretable decomposition.

\textbf{Multiplicative Separability}
Similarly, we detect multiplicative separability by testing whether our emulator $f$ decomposes into sub-functions \( f_1 \) and \( f_2 \) operating on distinct input subsets \( \mathbf{x}_1 \) and \( \mathbf{x}_2 \), such that \( y = f_1(\mathbf{x}_1) \cdot f_2(\mathbf{x}_2) \). To verify separability between a pair of variables \( (x_i, x_j) \) where \( i \neq j \), we test for the form \( y = f_1(x_i) \cdot f_2(x_j) \), allowing for a potential additive scalar constant \( \beta \) giving \( y = f_1(x_i) \cdot f_2(x_j) + \beta \). This is done by verifying the mixed second-order partial derivatives relationship:
\begin{equation}
    \text{med}\left(\left|\frac{\partial^2 y}{\partial x_i \partial x_j} \frac{1}{(y-\beta_{\text{med}})} - 
    \frac{\partial y}{\partial x_i}
    \frac{\partial y}{\partial x_j}
    \frac{1}{(y-\beta_{\text{med}})^2}
    \right|\right) < \epsilon_{\text{mul}}
\end{equation}

where \( \epsilon_{\text{mul}} \) is an empirically determined threshold for negligible interactions, and \( \beta_{\text{med}} = \text{med}(\beta) \), with: $\beta = y - \frac{\partial y}{\partial x_i}\cdot \frac{\partial y}{\partial x_j}\cdot \frac{1}{\partial^2 y/\partial x_i \partial x_j}$.
Since \( \beta \) should be constant across all input samples when the separation is valid, we additionally verify that its scaled scatter is small:
\begin{equation}
    \frac{\text{med}(|\beta - \text{med}(\beta)|)}{\text{med}(|y|)} < \epsilon_{\beta_{mad}}
\end{equation}
Where \( \epsilon_{\beta_{mad}} \) is an empirically determined threshold for negligible scatter. Again, when multiple valid separations exist, we select the configuration minimizing \( \dim(\mathbf{x}_2) \) to prioritize the most interpretable decomposition. Numerical values for threshold parameters are given in Table \ref{tab:thresholds} \corrb{and the corresponding criteria used in noisy scenarios are detailed in Appendix~\ref{app:sepbench}}.

\begin{table}[h]
\centering
\begin{tabular}{lc}
\toprule
\textbf{Criterion} & \textbf{Threshold Value} \\
\midrule
$\epsilon_{\text{add}}$ & $10^{-3}$ \\
$\epsilon_{\text{mul}}$ & $10^{-3}$ \\ 
$\epsilon_{\beta_{\text{mad}}}$ & $10^{-3}$ \\
\bottomrule
\end{tabular}
\caption{\textbf{Detection thresholds for separability analysis} \corrr{in noiseless conditions; noise-adaptive relaxation is described in Appendix~\ref{app:sepbench}.}}
\label{tab:thresholds}
\end{table}

\textbf{Recursive Structure Search}  
Upon detecting separability, we emulate each sub-function using distinct \texttt{NestyNet} instances and fit the resulting composite tree of sub-models. Separability tests are then performed on tree nodes where necessary—that is, on multivariate nodes where tests have not yet been applied. This modular, recursive approach enables iterative decomposition, allowing each sub-function to undergo further separability analysis and progressively transforming complex datasets into interpretable graphs of simpler models.  

When no separability is detected in \(f(\mathbf{x})\), we additionally examine separabilities on transformed versions \(g_{\text{NL}}(f(\mathbf{x}))\) using a library of common nonlinearities: $g \in F_{\text{NL}}$ with $F_{\text{NL}} = \{\placeholder^{-1}, \placeholder^2, \sqrt{\placeholder}, \exp, \log, \cos\}$. For this step, we re-fit a composite tree of \texttt{NestyNet} instances that incorporates the trial nonlinear transformation before the node of  being tested for separability. This capability allows the discovery of nested structures such as $
f(x_1, x_2) = \sqrt{f_1(x_1) + f_2(x_2)},$ as illustrated in Figure~\ref{fig:physo_struct_workflow} (Panel a).

\subsection{Symbolic Regression (SR)}
\label{subsec:SR}

\begin{figure}[h]
\begin{center}
\includegraphics[angle=0, clip, width=1.\hsize]{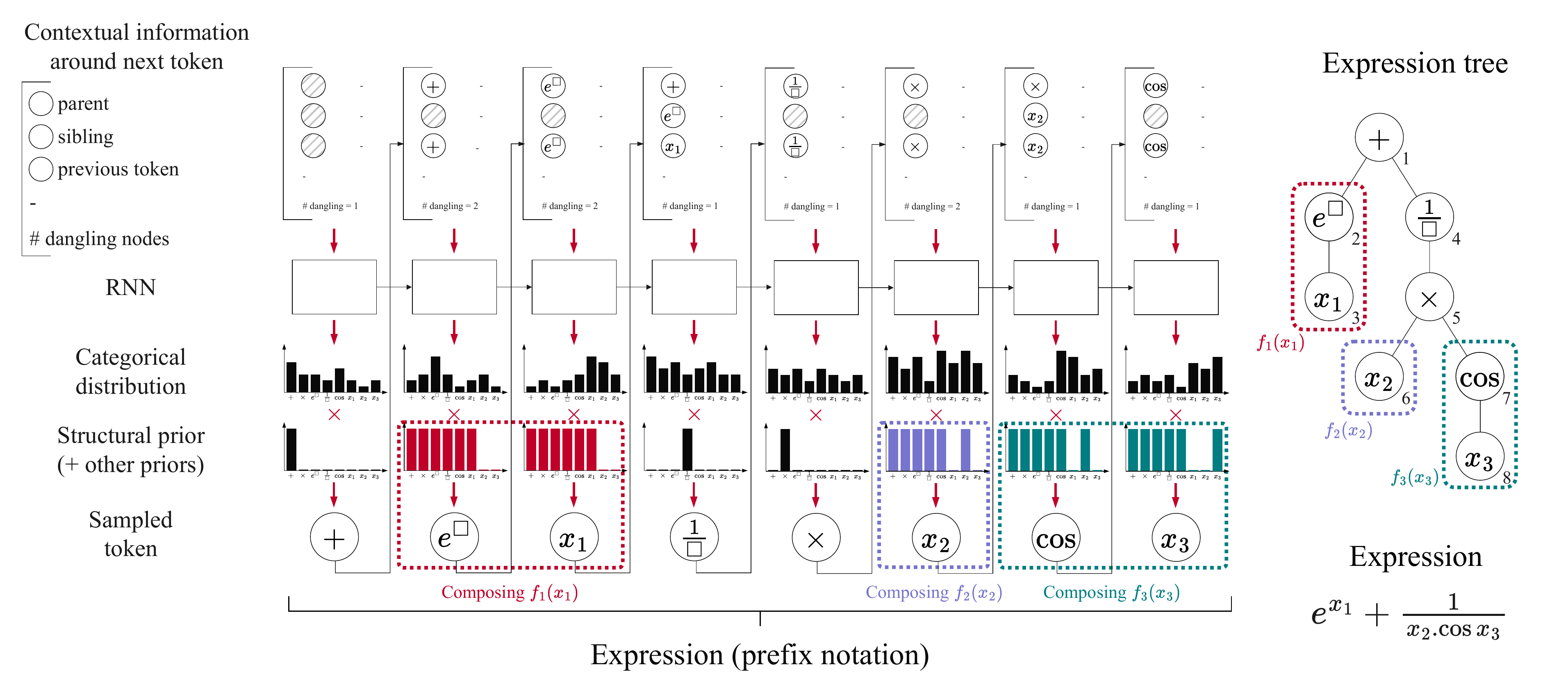}
\caption{\textbf{RNN-based expression generation with a structural prior.} 
An RNN generates a symbolic expression sequentially in prefix notation. At each step, it outputs a categorical distribution over tokens, modulated by a deterministic structural prior derived from a discovered separability tree. The adjusted distribution is sampled to select the next token, and this process is repeated until the full expression is obtained, which can be represented as a tree or in human-readable form. Here, the structural prior encourages a form such as ${\textcolor{my_red}{f_1(x_1)}} + \tfrac{1}{\textcolor{my_purple}{f_2(x_2)}\cdot \textcolor{my_cyan}{f_3(x_3)}}$, while allowing the RNN to freely compose the sub-functions $\textcolor{my_red}{f_1}$, $\textcolor{my_purple}{f_2}$, and $\textcolor{my_cyan}{f_3}$. For example, starting with the $+$ operator in prefix notation steers the search toward separation between the branch depending on $x_1$ and the branch depending on $(x_2,x_3)$, while \corrr{strongly discouraging} variables outside each branch during sub-function generation.}
\label{fig:embedding}
\end{center}
\end{figure}

\textbf{Structural Prior Integration}  
The discovered graph structure guides the SR process through probabilistic priors, improving search efficiency without imposing rigid constraints. Our framework uses a recurrent neural network (RNN) to sequentially generate trial expressions in prefix notation\footnote{Prefix notation writes operations before their arguments, eliminating the need for parentheses. For example, $a + \cos(b)$ is written as $\{+, a, \cos, b\}$ in this notation. This notation can be obtained by representing an expression as a tree and listing its nodes first in depth and then left to right as illustrated on Figure \ref{fig:embedding}}, while dynamically encouraging structural compatibility. At each step, the RNN outputs a categorical distribution over the token vocabulary, from which a token is sampled. Repeating this process generates a complete expression in prefix form, which can be straightforwardly converted back to standard human-readable notation (i.e. infix notation). Throughout generation, the algorithm tracks its position within the separability tree and deterministically adjusts the RNN’s output distribution according to a `structural' prior, \corrr{encouraging} compliance with the constraints of each node.

Specifically, when composing a sub-expression associated with a separated node, the probability of sampling input variables outside the allowed subset is reduced to near-zero values\footnote{Kept non-zero to preserve theoretical exploration capacity.}. At separability nodes, the distribution is biased toward relevant operators: additive separabilities favor $\{+, -\}$, multiplicative separabilities favor $\{\times, /\}$, and nodes representing nonlinearities from $F_{\text{NL}}$ \corrr{strongly favor} the corresponding operator. This approach preserves the RNN's exploratory capability while strongly encouraging structurally valid expressions. This process is illustrated on Figure~\ref{fig:embedding}.

We complement \corrr{these priors} with length priors on sub-functions, initially based on the number of input variables as a proxy for complexity. Specifically, each sub-expression is encouraged to have a length roughly equal to $2 \times (\text{number of input variables})$, using a Gaussian soft prior with scale 1.5. More sophisticated complexity measures can be incorporated in future implementations.

\corrr{Formally, let $o_t \in \mathbb{R}^{|\mathcal{L}|}$ denote the RNN's output logits over the token library $\mathcal{L}$ at generation step $t$, and let $m_t \in [0,1]^{|\mathcal{L}|}$ collect the weights assigned to each candidate token by the active priors---structural, per-sub-function length, and the syntactic and dimensional-analysis constraints---combined element-wise. Sampling is performed from the modulated logits
\begin{equation}
    \tilde{o}_t = o_t + \log m_t, \qquad \tau_t \sim \mathrm{Categorical}\big(\mathrm{softmax}(\tilde{o}_t)\big),
    \label{eq:logit_modulation}
\end{equation}
so that a token ruled out by a hard constraint ($m_{t,i} = 0$) receives a logit of $-\infty$ irrespective of the policy's preference, a token merely discouraged by a soft prior ($0 < m_{t,i} < 1$) is down-weighted but remains reachable, and an unconstrained token ($m_{t,i} = 1$) is sampled from the learned policy unchanged. Following \citet{PetersenDSR}, the same modulated distribution is used both for sampling and for the log-probabilities entering the policy-gradient update, so that the two remain consistent; further details are given in Appendix~\ref{app:rl_sr}.}

\textbf{Reinforcement learning-based SR}  
We employ a deep reinforcement learning (RL) approach to train the expression generator policy. At each iteration, a batch of expressions is generated according to the structural prior described above, as well as additional priors. Each generated expression is evaluated based on its fit quality to the dataset \(\{\mathbf{x}, y\}\), first optimizing any free constants using \texttt{LBFGS} \citep{LBFGS}, leveraging automatic differentiation of the trial expressions.  

For a trial expression \(f\), we define the reward as $R = 1 / (1 + \text{NRMSE})$ where NRMSE denotes the normalized root mean squared error. $R \in [ 0,1 ]$ where $1$ denotes a perfect fit. Policy gradients are then approximated based on the top 5\% of candidates, following the risk-seeking optimization strategy \citep{PetersenDSR} adapted from \citep{risk_averse_rl}. Training continues until the policy consistently proposes expressions that fit the data well.  Further details on our RL-based symbolic regression strategy are provided in Appendix \ref{app:rl_sr}.

The complete workflow (Figure~\ref{fig:physo_struct_workflow}, Panel b) thus combines structural awareness with the expressive power of deep learning SR, where priors focus the search space.

\section{Experiments}
\label{sec:results}

\corrr{We evaluate our framework across four key dimensions: validating standalone separability detection (\S\ref{subsec:exp:sepbench}), demonstrating state-of-the-art exact equation recovery and noise robustness on the Feynman benchmark (\S\ref{subsec:exp:feynman}), dissecting individual component contributions via ablation (\S\ref{subsec:exp:ablation}) and showing that downstream performance degrades gracefully to RL-based SR when structural detection fails (\S\ref{subsec:exp:sensitivity}).}

\subsection{Separability Benchmark}
\label{subsec:exp:sepbench}

\corrr{\textbf{Setup}} We introduce a separability benchmark designed to evaluate the performance of our separability-detection algorithm, i.e., the pre-processing stage preceding symbolic regression. The benchmark comprises 24 synthetic datasets for which the ground-truth separability structure is known. These include additively separable cases, multiplicatively separable cases, instances where separability is embedded within non-linear transformations, and critically, cases that contain \emph{no} separability—allowing us to assess the false-positive rate. Full descriptions of all 24 challenges and evaluation protocol are provided in Appendix \ref{app:sepbench}.

\begin{table}[h]
\centering
\resizebox{0.65\columnwidth}{!}{
\begin{tabular}{cc|cccc}
\rowcolor[HTML]{EFEFEF} 
\multicolumn{2}{c|}{\cellcolor[HTML]{EFEFEF}}                                      & \multicolumn{4}{c}{\cellcolor[HTML]{EFEFEF}Noise} \\
\rowcolor[HTML]{EFEFEF} 
\multicolumn{2}{c|}{\multirow{-2}{*}{\cellcolor[HTML]{EFEFEF}Separability}}        & 0 \%        & 1 \%       & 5 \%      & 10 \%      \\ \hline
\cellcolor[HTML]{EFEFEF} & $f_a + f_b$    & 100.0          & 81.2          & 75.0          & 75.0          \\
\rowcolor[HTML]{EFEFEF} 
\multirow{-2}{*}{\cellcolor[HTML]{EFEFEF}Direct separability} & $f_a \cdot f_b$    & 100.0       & 97.7       & 86.4      & 72.7       \\
\cellcolor[HTML]{EFEFEF} & $g(f_a + f_b)$ & 100.0          & 90.0          & 80.0          & 60.0          \\
\rowcolor[HTML]{EFEFEF} 
\multirow{-2}{*}{\cellcolor[HTML]{EFEFEF}Nested separability} & $g(f_a \cdot f_b)$ & 100.0       & 100.0      & 50.0      & 50.0       \\
\multicolumn{2}{c|}{No separability}      & 100.0          & 100.0         & 100.0         & 100.0         \\ \hline
\rowcolor[HTML]{EFEFEF} 
                         &                & \textbf{100.0} & \textbf{93.8} & \textbf{78.3} & \textbf{76.5}
\end{tabular}}
\caption{\corrb{\textbf{Strong robustness to noise and false positives.}  
Separability-detection accuracy (in \%) across 24 challenges, evaluated at multiple noise levels. Cases include additive, multiplicative, and nested separabilities, as well as non-separable datasets. The method maintains high accuracy under noise and produces no false-positive detections even at higher noise levels.}}
\label{table:sepbench_summary}
\end{table}

\corrr{\textbf{Robust separability detection}}
{A summary of results is presented in Table \ref{table:sepbench_summary}. Our method reliably detects both additive and multiplicative separabilities, including cases where they are nested within non-linear functions. It also exhibits strong robustness to noise, retaining most of its detection capability even at a 10\% noise level. \corrr{While performance is generally robust, in noisy scenarios, the method exhibits slightly lower success rates on multiplicative separabilities compared to additive ones, and on nested structures relative to non-nested ones—reflecting the more indirect nature of multiplicative and nested detection criteria.} Importantly, even though higher noise can obscure true separabilities, the method remains conservative: \corrr{on the non-separable challenges of this benchmark, it produces \emph{no false positives} at any noise level. Detection on real physical equations is analysed in \S\ref{subsec:exp:feynman} and \S\ref{subsec:exp:sensitivity}, where a stricter criterion---counting any incorrect variable partition or composition operator, not only spurious detection on non-separable targets---yields a small but non-zero misidentification rate.}}

\subsection{Feynman Benchmark}
\label{subsec:exp:feynman}

\corrr{\textbf{Setup}} \corrb{We now evaluate the full pipeline—separability detection followed by structure-aware symbolic regression. We benchmark} our method using the standardized \texttt{SRBench} framework \href{https://github.com/cavalab/srbench}{\color{mydarkgrey} \raisebox{-0.07em}{\faGithub}\,cavalab/srbench}
\citep{SRBench}, comparing against 18 baseline methods on \corrr{116} ground-truth equations from the Feynman SR benchmark \citep{AIFeynman} \corrb{to be exactly recovered from their associated data. The full benchmarking protocol is given in Appendix \ref{app:feynman}.}

\begin{figure}[h]
\includegraphics[angle=0, clip, width=0.9\hsize]{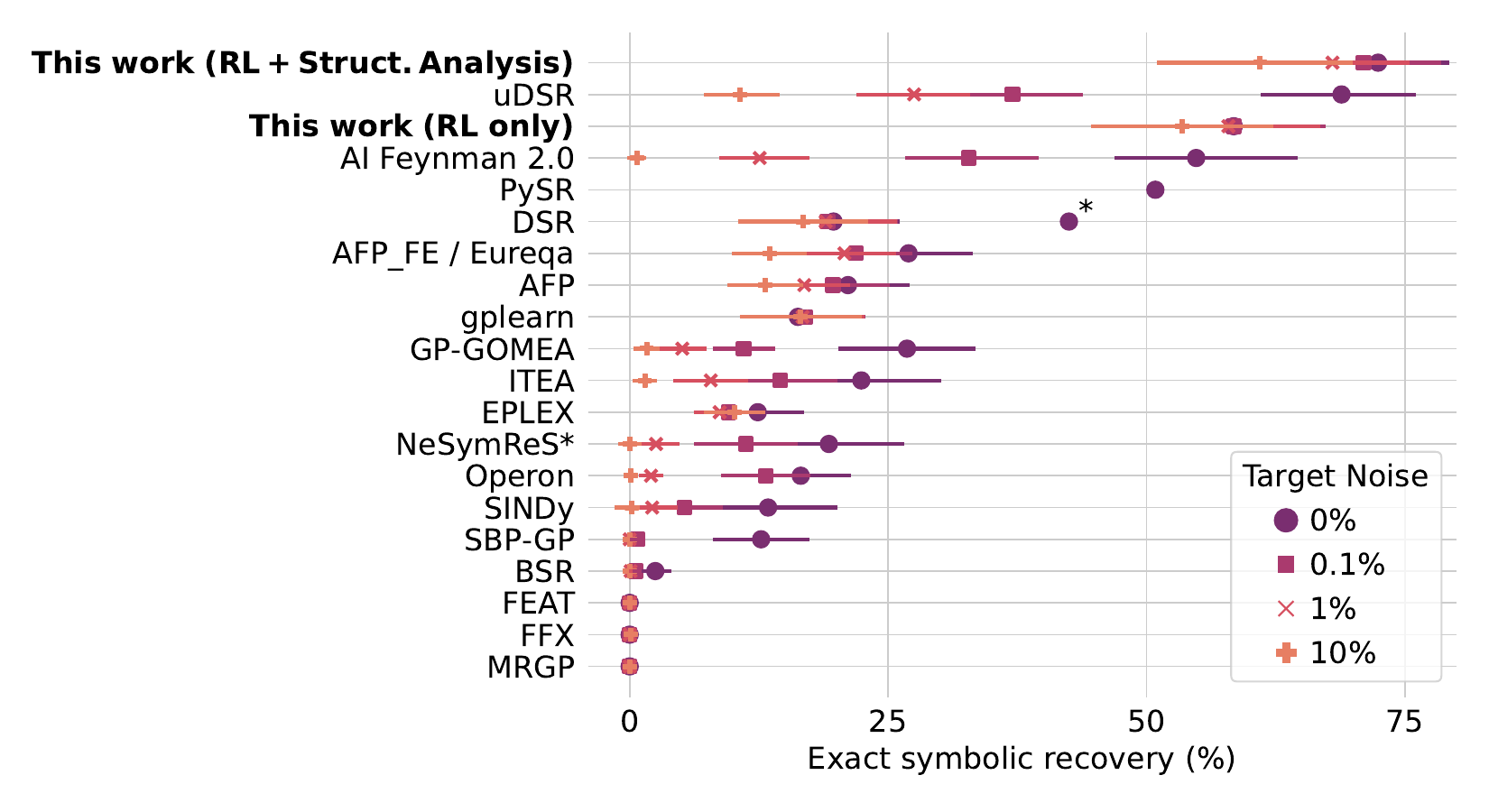}

\vspace{0.15cm}
\begin{minipage}{1.0\textwidth}
\footnotesize
\raggedright
\textsuperscript{*} \corrr{Result reported in \citet{uDSR_DSRbased}.}
\end{minipage}

\caption{\textbf{State-of-the-art exact recovery and noise robustness on SRBench.} Exact symbolic recovery rates across four noise levels ($0\%$, $0.1\%$, $1\%$, and $10\%$) on \corrr{116} Feynman problems from \texttt{SRBench} \citep{SRBench}. Our method outperforms all baseline categories—traditional structure analysis, pure deep RL, and hybrid approaches—\corrr{exhibiting exceptional noise resilience ($61.2\%$ exact recovery at $10\%$ noise, a 1--2 order-of-magnitude increase over prior structure-aware methods)}. An ablation applying our RL-based search without prior structure analysis is included for reference. Error bars, when available, represent 95\% confidence intervals \citep{SRBench, uDSR_DSRbased, LLM_PySR}.}
\label{fig:SRBench}
\end{figure}

\corrr{\textbf{Equation recovery performance.}} Figure~\ref{fig:SRBench} compares our method against baseline approaches across the Feynman benchmark. We additionally include an ablation where pre-processing structure analysis is omitted and RL-based symbolic regression is applied directly \corrr{(\texttt{RL-only})}. In \corrr{noiseless scenarios}, our full method (RL with structure analysis) achieves state-of-the-art performance with a $72.4\%$ exact recovery rate, outperforming: (1) \texttt{AIF} (the original separability-based approach), (2) pure RL methods (\texttt{DSR}, our RL-only ablation), and (3) hybrid approaches (\texttt{uDSR}).

\corrr{\textbf{Robustness.} Crucially, our framework is the first structure-aware symbolic regression method to exhibit strong resilience to noise, retaining a $61.2\%$ exact recovery rate even at $10\%$ noise. By contrast, prior approaches leveraging structural constraints degrade severely under noise: \texttt{AIF} drops to $0.7\%$ \citep{SRBench}, while its hybrid variant \texttt{uDSR} reaches $10.7\%$ \citep{uDSR_DSRbased}---representing a 1--2 order-of-magnitude improvement in favor of our approach. This robustness stems from two key factors: (1) our detector's high specificity, which virtually eliminates false positives and prevents misguidance; and (2) our use of a \emph{soft} inductive bias rather than rigid constraints, allowing the search to gracefully fall back to baseline RL-based symbolic regression when structural guidance is inaccurate (\S\ref{subsec:exp:ablation} and \S\ref{subsec:exp:sensitivity}).}

\begin{table}[h]
\centering
\resizebox{0.9\textwidth}{!}{
\begin{tabular}{ccccccc}
\rowcolor[HTML]{EFEFEF} 
\multicolumn{1}{c|}{\cellcolor[HTML]{EFEFEF}} &
  \multicolumn{2}{c|}{\cellcolor[HTML]{EFEFEF}} &
  \multicolumn{4}{c}{\cellcolor[HTML]{EFEFEF}Noise} \\
\rowcolor[HTML]{EFEFEF} 
\multicolumn{1}{c|}{\multirow{-2}{*}{\cellcolor[HTML]{EFEFEF}Level}} &
  \multicolumn{2}{c|}{\multirow{-2}{*}{\cellcolor[HTML]{EFEFEF}Separability}} &
  0 \% &
  0.1 \% &
  1 \% &
  10 \% \\ \hline
\multicolumn{1}{c|}{} &
  \cellcolor[HTML]{EFEFEF} &
  \multicolumn{1}{c|}{$f_a + f_b$} &
  87.5 (8) &
  87.5 (8) &
  100.0 (8) &
  100.0 (8) \\
\multicolumn{1}{c|}{} &
  \multirow{-2}{*}{\cellcolor[HTML]{EFEFEF}Direct separability} &
  \multicolumn{1}{c|}{\cellcolor[HTML]{EFEFEF}$f_a \cdot f_b$} &
  \cellcolor[HTML]{EFEFEF}64.5 (93) &
  \cellcolor[HTML]{EFEFEF}65.6 (93) &
  \cellcolor[HTML]{EFEFEF}41.9 (93) &
  \cellcolor[HTML]{EFEFEF}1.1 (93) \\
\multicolumn{1}{c|}{\multirow{-3}{*}{Top level}} &
  \multicolumn{2}{c|}{No separability} &
  88.9 (9) &
  88.9 (9) &
  88.9 (9) &
  77.8 (9) \\ \hline
\multicolumn{3}{c|}{\textbf{Top-level overall}} &
  \textbf{68.2 (110)} &
  \textbf{69.1 (110)} &
  \textbf{50.0 (110)} &
  \textbf{14.5 (110)} \\
 &
   &
   &
   &
   &
   &
   \\ \hline
\multicolumn{1}{c|}{} &
  \cellcolor[HTML]{EFEFEF} &
  \multicolumn{1}{c|}{$f_a + f_b$} &
  15.8 (19) &
  5.3 (19) &
  10.5 (19) &
  0.0 (19) \\
\multicolumn{1}{c|}{} &
  \multirow{-2}{*}{\cellcolor[HTML]{EFEFEF}Direct separability} &
  \multicolumn{1}{c|}{\cellcolor[HTML]{EFEFEF}$f_a \cdot f_b$} &
  \cellcolor[HTML]{EFEFEF}35.7 (126) &
  \cellcolor[HTML]{EFEFEF}35.7 (126) &
  \cellcolor[HTML]{EFEFEF}14.3 (126) &
  \cellcolor[HTML]{EFEFEF}0.8 (126) \\
\multicolumn{1}{c|}{\multirow{-3}{*}{Deeper levels}} &
  \multicolumn{2}{c|}{No separability} &
  100.0 (379) &
  99.7 (379) &
  100.0 (379) &
  100.0 (379) \\ \hline
\multicolumn{3}{c|}{\textbf{Deeper overall}} &
  \textbf{81.5 (524)} &
  \textbf{80.9 (524)} &
  \textbf{76.1 (524)} &
  \textbf{72.5 (524)}
\end{tabular}
}
\caption{\corrr{\textbf{Separability detection performance on the Feynman benchmark.} Success rates (\%) for identifying true separabilities, with total counts in parentheses, evaluated at top-level roots and aggregated across deeper hierarchical sub-functions. In complex equations (up to $9$ dimensions and $7$ nested levels), our detector remains conservative against false positives. Detection is evaluated here without nested non-linear checks (ablation~4, \S\ref{subsec:exp:ablation}), as symbolic checkers cannot reliably verify ground-truth separability under a nonlinear wrapper.}}
\label{table:feynman_sep}
\end{table}

\corrr{\textbf{Structure recovery performance.}} 
\corrr{We provide a granular evaluation of separability detection across the Feynman equations in Table~\ref{table:feynman_sep}. Across these equations—which reach up to $9$ dimensions and $7$ levels of nesting—the general trends from our synthetic benchmarks hold: multiplicative structures are more challenging than additive ones, noise reduces sensitivity\footnote{The apparent improvement in the additive row reflects the small number of top-level additive cases ($n=8$, a single equation shifts the rate by $12.5$ points).}, and—as newly observed here—deeper hierarchical levels become progressively harder to detect. Crucially, even in this complex setting, our detector remains conservative and generates very few false positives (maintaining $77.8\%$--$88.9\%$ accuracy on non-separable top-level functions depending on noise level, and $100\%$ on deeper sub-functions). While prior work lacks a comparable granular breakdown for direct comparison, we provide this analysis to establish a baseline for future research on structure discovery.}

\subsection{Ablation Study}
\label{subsec:exp:ablation}

\begin{table*}[ht]
\centering
\hspace*{3.52cm}\includegraphics[trim={0 25 0 0},clip,width=0.81\textwidth]{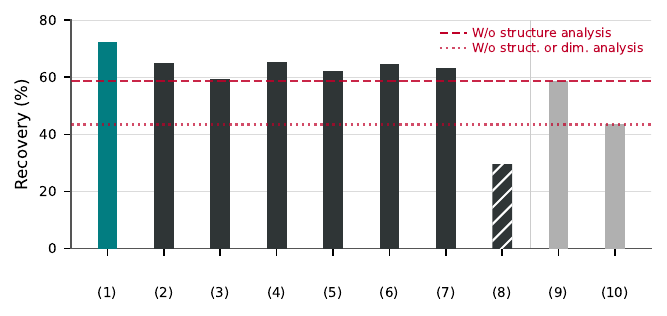}\\[0.02cm]
\resizebox{1.\textwidth}{!}{
\begin{tabular}{cc *{10}{>{\centering\arraybackslash}p{0.9cm}}}
\rowcolor[HTML]{EFEFEF} 
\multicolumn{2}{c}{\cellcolor[HTML]{EFEFEF}} &
  \cellcolor[HTML]{EFEFEF}\textbf{(1)} &
  \textbf{(2)} &
  \textbf{(3)} &
  \textbf{(4)} &
  \textbf{(5)} &
  \textbf{(6)} &
  \textbf{(7)} &
  \textbf{(8)} &
  \textbf{(9)} &
  \textbf{(10)} \\ \hline
\cellcolor[HTML]{EFEFEF} &
  \multicolumn{1}{c|}{Additive Separability} &
  \gcheck &
   &
  \gcheck &
  \gcheck &
  \gcheck &
  \gcheck &
  \gcheck &
  \gcheck &
   &
   \\
\rowcolor[HTML]{EFEFEF} 
\cellcolor[HTML]{EFEFEF} &
  \multicolumn{1}{c|}{\cellcolor[HTML]{EFEFEF}Multiplicative Separability} &
  \gcheck &
  \cellcolor[HTML]{EFEFEF}\gcheck &
   &
  \gcheck &
  \gcheck &
  \gcheck &
  \cellcolor[HTML]{EFEFEF}\gcheck &
  \cellcolor[HTML]{EFEFEF}\gcheck &
   &
  \cellcolor[HTML]{EFEFEF} \\
\cellcolor[HTML]{EFEFEF} &
  \multicolumn{1}{c|}{Nested Separability} &
  \gcheck &
  \gcheck &
  \gcheck &
   &
  \gcheck &
  \gcheck &
  \gcheck &
  \gcheck &
   &
   \\
\rowcolor[HTML]{EFEFEF} 
\cellcolor[HTML]{EFEFEF} &
  \multicolumn{1}{c|}{\cellcolor[HTML]{EFEFEF}\texttt{NestyNet} Emulator\textsuperscript{a}} &
  \gcheck &
  \cellcolor[HTML]{EFEFEF}\gcheck &
  \gcheck &
  \gcheck &
   &
  \gcheck &
  \cellcolor[HTML]{EFEFEF}\gcheck &
  \cellcolor[HTML]{EFEFEF}\gcheck &
   &
  \cellcolor[HTML]{EFEFEF} \\
\cellcolor[HTML]{EFEFEF} &
  \multicolumn{1}{c|}{Soft Structural Prior\textsuperscript{b}} &
  \gcheck &
  \gcheck &
  \gcheck &
  \gcheck &
  \gcheck &
   &
  \gcheck &
   &
   &
   \\
\rowcolor[HTML]{EFEFEF} 
\multirow{-6}{*}{\cellcolor[HTML]{EFEFEF}\rotatebox{90}{\begin{tabular}[c]{@{}c@{}}Structure \\ Analysis\end{tabular}}} &
  \multicolumn{1}{c|}{\cellcolor[HTML]{EFEFEF}Sub-functions Length Prior} &
  \gcheck &
  \cellcolor[HTML]{EFEFEF}\gcheck &
  \gcheck &
  \gcheck &
  \gcheck &
  \gcheck &
   &
  \cellcolor[HTML]{EFEFEF} &
   &
  \cellcolor[HTML]{EFEFEF} \\ \hline
\cellcolor[HTML]{EFEFEF} &
  \multicolumn{1}{c|}{Dimensional Analysis} &
  \gcheck &
  \gcheck &
  \gcheck &
  \gcheck &
  \gcheck &
  \gcheck &
  \gcheck &
  \gcheck &
  \gcheck &
   \\
\rowcolor[HTML]{EFEFEF} 
\multirow{-2}{*}{\cellcolor[HTML]{EFEFEF}} &
  \multicolumn{1}{c|}{\cellcolor[HTML]{EFEFEF}RL-based SR} &
  \gcheck &
  \cellcolor[HTML]{EFEFEF}\gcheck &
  \gcheck &
  \gcheck &
  \gcheck &
  \gcheck &
  \gcheck &
  \cellcolor[HTML]{EFEFEF}\gcheck &
  \gcheck &
  \cellcolor[HTML]{EFEFEF}\gcheck \\ \hline
\multicolumn{2}{c|}{\begin{tabular}[c]{@{}c@{}}Feynman Benchmark \\ Recovery Score\end{tabular}} &
  \textbf{72.4\%} &
  65.1\% &
  59.5\% &
  65.5\% &
  62.1\% &
  64.7\% &
  63.4\% &
  29.3\% &
  58.6\% &
  43.5\%
\end{tabular}
}

\vspace{0.15cm}
\begin{minipage}{1.0\textwidth}
\footnotesize
\raggedright
\textsuperscript{a} Replaced by a standard MLP architecture detailed in Appendix~\ref{app:mlp_ablation} when omitted.\\[1pt]
\textsuperscript{b} Enforced as a rigid constraint from which the RNN cannot deviate when omitted.
\end{minipage}

\caption{\corrr{\textbf{Ablation analysis of individual components on the Feynman benchmark.} Exact recovery scores when components are sequentially deactivated. \texttt{NestyNet}, multiplicative separability detection, and soft---rather than rigid---prior injection emerge as the key load-bearing components. Even when structure discovery is degraded by ablations, the method gracefully falls back to baseline RL-based SR performance thanks to the soft prior mechanism. Only when structural guidance is simultaneously unfollowable and enforced rigidly (ablation~8, hatched) does performance collapse below the baseline.}}

\label{table:ablations}
\end{table*}

\corrr{To isolate the sources of improvement, we sequentially deactivate individual components while monitoring exact symbolic recovery on the Feynman benchmark, following the same protocol as previously (evaluated across two seeds). Results are reported in Table~\ref{table:ablations}.}

\corrr{\textbf{Structural detector contributions.} The accuracy of the derivative estimates is critical: replacing \texttt{NestyNet} with a standard MLP of comparable fit quality (ablation~5) costs $10.3$ points. Among the structural detectors, multiplicative separability is the primary driver of recovery (costing $12.9$ points when removed, ablation~3),\footnote{While additive separability is the only structure exploited by \texttt{AIF} and \texttt{uDSR}, its removal here costs only $7.3$ points (ablation~2). Additively separable targets in this benchmark are often simple enough to be recovered by unguided search, whereas multiplicative structures typically govern harder, higher-dimensional problems where guidance is genuinely load-bearing.} while nested detection contributes a further $6.9$ points (ablation~4) by unlocking deeply buried hierarchies.}

\corrr{\textbf{Soft priors enable graceful fallback.} Crucially, because the discovered hierarchy acts as a \textit{soft} prior, the generator gracefully falls back to standard RL-based SR when misdirected. Consequently, no \textit{single} ablation performs worse than the structure-agnostic baseline (ablation~9). The ablations targeting \emph{how} structure is injected reveal why: enforcing the hierarchy as a rigid constraint costs $7.7$ points (ablation~6) because detection errors become unrecoverable, while removing the per-sub-function length prior costs $9.0$ points (ablation~7) because the generator prematurely exhausts its token budget on the first sub-function it attempts to compose.}

\corrr{Stripping both simultaneously (ablation~8) causes a catastrophic collapse to $29.3\%$---worse than a baseline completely stripped of both structure and dimensional analysis (ablation~10). Guidance that is simultaneously unfollowable (due to an unmanaged token budget) and inescapable (due to rigid constraints) is strictly worse than no guidance at all. The two mechanisms are therefore complementary: the length prior makes structural information actionable, while the soft prior makes it safe, enabling a graceful fallback.}

\corrr{In summary, our performance gains stem directly from the key capabilities introduced in this work: multiplicative and nested structure discovery powered by \texttt{NestyNet}, combined with a \emph{soft} inductive bias. Together, they resolve the double limitation of prior approaches, which were restricted to top-level additive structures and bound by rigid constraints.}

\subsection{Sensitivity to Structural Misdetection}
\label{subsec:exp:sensitivity}

\corrr{We now examine how our pipeline behaves when structure discovery fails, analysing performance on the Feynman benchmark at a finer granularity. Two observations frame this section. First, misidentification is rare: it affects 15 of 116 equations at zero noise. Second, when it does occur, our method falls back gracefully to standard RL-based SR performance, which then succeeds or fails on its own terms rather than collapsing.}

\begin{figure}[h]
\includegraphics[angle=0, clip, width=1.\hsize]{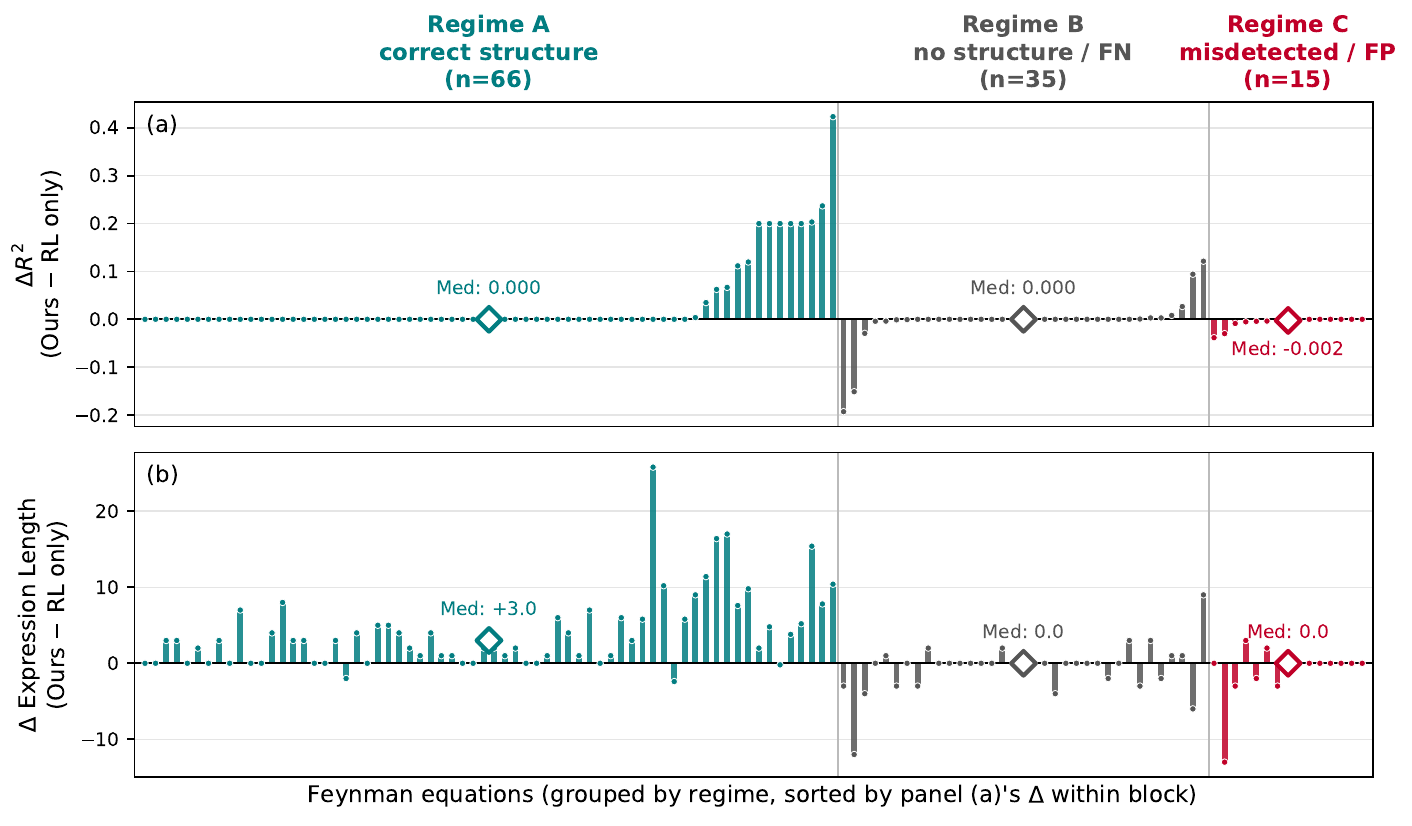}
\caption{\corrr{\textbf{Soft structural priors provide substantial upside when correct and a safe fallback when misidentified.} Paired per-equation differences ($\Delta = \text{Ours} - \text{RL-only}$) for test $R^2$ (a) and expression length (b), grouped by detection regime and sorted within each block by panel (a)'s $\Delta$; panel (b) preserves panel (a)'s ordering so equations align vertically across panels. \textbf{Regime A} (correct structure) leaves the median unchanged---most of these equations are already recovered by the unguided baseline---but yields large gains on a substantial minority, with a tail reaching $\Delta R^2 = +0.42$, at the cost of slightly longer expressions. \textbf{Regime B} (undetected structure) applies a uniform prior and is therefore equivalent to the baseline by construction; the residual scatter reflects run-to-run search variance alone. \textbf{Regime C} (misdetected structure) returns close to unguided RL search, with a small negative median and no expression bloat.}}
\label{fig:buckets}
\end{figure}

\corrr{\textbf{Detection regimes}
We partition the benchmark into three regimes according to the outcome of structure discovery: correct detection (Regime~A), no detection---a false negative (Regime~B), and misidentification---a false positive (Regime~C). We define Regime~C strictly, as any wrong variable partition, wrong composition operator, or separability reported where none exists. Figure~\ref{fig:buckets} reports paired per-equation differences against the structure-free RL-only baseline. Regime~B (no detection/FN) reverts to the baseline by construction, since a uniform prior carries no structural information; the residual scatter reflects only run-to-run search variance. Regime~A (correct structure) yields substantial gains in fit quality, while Regime~C (misdetection) incurs a degradation that is statistically detectable but negligible in magnitude.}

\corrr{\textbf{Misdetection carries a bounded cost}
We attribute the small penalty in Regime~C to search effort spent exploring the incorrect skeleton before the prior ceases to be followed. Across noise levels, the cost of structural misdetection is bounded: $\Delta R^2 \in [-0.013, -0.002]$ at $0\%$ noise, widening to $[-0.109, -0.001]$ at $10\%$ noise, where the misidentified subset also grows (15 equations at $0\%$ and $0.1\%$ noise, 22 at $1\%$, and 26 at $10\%$). The penalty therefore becomes appreciable only in noisy regimes. A case-by-case account of all 15 misidentifications is given in Appendix~\ref{app:bucket_c}, where our method remains competitive in recovery, accuracy, and compactness against published baselines despite operating on an incorrect skeleton.}

\begin{figure}[h]
\centering
\includegraphics[angle=0, clip, width=1.\hsize]{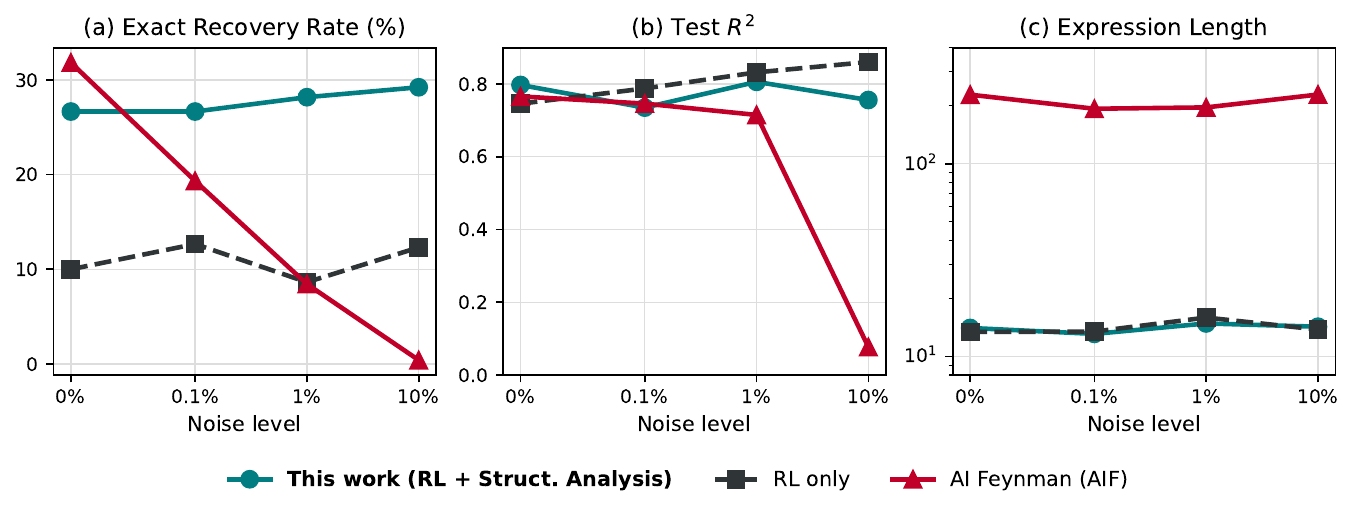}
\caption{\corrr{\textbf{Graceful fallback under structural misdetection (Regime C).} Performance restricted to the equations for which structure discovery returned an incorrect skeleton, isolated separately at each noise level. Because the misidentified subset differs in membership across noise levels, only vertical gaps at a fixed noise level are meaningful; absolute heights are not comparable along the horizontal axis. \textbf{(a)} Exact recovery rate (\%): \texttt{AIF} collapses under misdetection, whereas our soft prior tracks the unguided RL-only baseline at every noise level. \textbf{(b)} Mean test $R^2$, showing that an incorrect structural prior carries only a bounded fitting penalty. \textbf{(c)} Mean expression length showing that misdetection causes no expression bloat relative to unguided search and that our expressions remain roughly an order of magnitude more compact than \texttt{AIF}'s.}}
\label{fig:graceful_fallback}
\end{figure}

\corrr{\textbf{Behaviour under noise}
To assess downstream sensitivity as detection degrades, we isolate at each noise level the subset of equations for which structure discovery returned an incorrect skeleton, and evaluate all methods on that same subset. Figure~\ref{fig:graceful_fallback} reports exact recovery, fit quality, and expression length for our method, the RL-only baseline, and \texttt{AIF}.\footnote{\corrr{Per-equation results for \texttt{uDSR} could not be obtained, and are not reported in \citep{SRBench}.}} Because the misidentified subset differs in membership at each noise level, absolute heights are not comparable across the horizontal axis---only vertical gaps at fixed noise are meaningful, which also accounts for the apparent slight improvement of some methods at higher noise. On these cases, \texttt{AIF} collapses entirely, whereas our method tracks its structure-free baseline at every noise level. Fit quality degrades by roughly $0.1$ in $R^2$ relative to that baseline at the highest noise level, far from \texttt{AIF}'s collapse, and expressions remain approximately an order of magnitude more compact than \texttt{AIF}'s even on the equations where our own detector fails.}

\corrr{Misidentification is therefore both rare and bounded in cost, and the soft structural prior ensures that its consequences remain confined to a modest loss of search efficiency rather than a failure mode.}

\section{Discussion \& Conclusion}
\label{sec:ccl}

\textbf{The Value of Symbolic Constraints}
Many SR exploration strategies are driven by accuracy alone, with minimal constraints on symbolic arrangement. Yet the optimization paths that maximize fit quality and those that lead to exact symbolic recovery are not necessarily aligned: a model can achieve increasingly accurate fits while diverging from the correct underlying expression. Separability-based analysis supplies guidance on symbolic arrangement, steering the search toward more faithful solutions. This is particularly valuable for RL and genetic-programming approaches, which traditionally access the data only through a scalar measure of fit quality; structural information provides a second, orthogonal signal.
\corrr{The mechanisms we introduce here broaden that signal, and our ablation study shows they are what drives the gain. Prior structure-discovery methods exploit only top-level additive splits; multiplicative and nested separability were out of reach because detecting them requires derivative estimates precise enough to be trusted---which is what \texttt{NestyNet} makes possible. These are exactly the components we identify empirically as load-bearing, and they are what allows us to outperform all other methods in both noiseless and noisy settings.}

\corrb{\textbf{Robustness}} \corrr{Our detector rarely reports structure where none exists: on synthetic non-separable targets it produces no false positives at any noise level, and on the Feynman equations it misidentifies structure in only 15 of 116 cases. Two properties underlie this---the stability of \texttt{NestyNet}'s derivative estimates in noisy regimes, and criteria that follow from exact derivative identities rather than \texttt{AIF}-style heuristics, which can fail in borderline cases (Appendix~\ref{app:aif_mul_sep}). The consequence is measurable downstream: where detection does fail, the \emph{soft} prior lets the generator deviate from the reported structure and fall back to its structure-free behaviour, bounding the cost of a misdetection to $\Delta R^2 \in [-0.013, -0.002]$ at zero noise and $[-0.109, -0.001]$ at $10\%$ noise, rather than inducing a failure mode (\S\ref{subsec:exp:sensitivity}). Rigid decompositions have no such floor: \texttt{AIF} and \texttt{uDSR} collapse, losing more than an order of magnitude of recovery at $10\%$ noise \citep{SRBench, uDSR_DSRbased}.}

\textbf{Limitations and Future Directions}
Our method is best suited to physical-science applications that value interpretable exact solutions over numerical approximation, unlike SR approaches that trade readability for accuracy through long expressions.\footnote{Those alternatives buy faster evaluation and better extrapolation, and remain a reasonable substitute for neural-network surrogates.}
\corrr{This is, to our knowledge, only the second line of work to tackle structure discovery for SR after the canonical \texttt{AIF}, since \texttt{uDSR} builds on the \texttt{AIF} pipeline rather than replacing it. We improve substantially on separability detectors, robustness, and performance, but much remains open. Detection has clear limits, visible in Table~\ref{table:feynman_sep}: sensitivity falls with hierarchical depth, and top-level multiplicative detection degrades sharply at high noise. Extending the nonlinearity library and improving sensitivity at deep nodes are the natural next steps. Application beyond benchmark data is a further direction: Appendix~\ref{app:cosmo} reports a preliminary end-to-end case study on cosmological simulation data, where no ground-truth formula exists.} \corrb{A further direction concerns complexity control. In empirical sciences, weighing model complexity alongside fit is valuable, and BIC- or MDL-based criteria have been developed to unify the two~\citep{exhaustive_sr, CADSR}. In the context of structural discovery, this could motivate adaptive thresholds for separability detection to control the effective model complexity.} \corrb{A principled treatment is complicated, however, by the fact that---unlike in standard SR---fit quality in structure discovery does not improve monotonically with complexity.}

\textbf{Conclusion}
\corrr{We introduced an SR framework that discovers the latent structure of physical data---additive and multiplicative separabilities, including those nested within nonlinear transformations---and injects it into symbolic search as a \emph{soft} prior. To our knowledge it is the first method to push structure discovery beyond top-level additive splits, and the first to retain that advantage under noise. On the Feynman benchmark it recovers $72.4\%$ of equations exactly, exceeding the seminal structure-discovery method \texttt{AIF} ($54.8\%$), its RL hybrid \texttt{uDSR-A} ($50.2\%$), and the five-technique ensemble \texttt{uDSR} ($68.9\%$). Under $10\%$ noise the margin widens sharply: $61.2\%$ against \texttt{uDSR}'s $10.7\%$ and \texttt{AIF}'s $0.7\%$. Structural guidance has until now been a noiseless-data technique; here it survives contact with realistic data.}

\corrr{Two choices account for this. Criteria grounded in exact derivative identities rather than heuristics make detection reliable enough to trust, and injecting the result as a soft prior rather than a hard decomposition makes it safe to act on when detection is nonetheless wrong. The second is what turns structure discovery from a brittle pre-processing step into a robust inductive bias---and what allows the module to attach to any SR backend able to accommodate probabilistic guidance.}

\section*{Acknowledgments}
This work is partially supported by Schmidt Futures, a philanthropic initiative founded by Eric and Wendy Schmidt as part of the Virtual Institute for Astrophysics (VIA). The work is in part supported by computational resources provided by Calcul Quebec and the Digital Research Alliance of Canada. Y.H. and L.P. acknowledge support from the Canada Research Chairs Program, the National Sciences and Engineering Council of Canada through grants RGPIN-2020-05073 and 05102.

\bibliography{refs}
\bibliographystyle{tmlr}

\newpage
\appendix
\onecolumn

\section{Formulas for Propagating Differential Quantities in Composite \texttt{NestyNet}}
\label{app:composite_fmls}

In this appendix, we provide detailed formulas describing how differential information is propagated through a composite \texttt{NestyNet} model $f$, composed of neural sub-layers $\{f_i\}_{i=1}^N$ arranged in a tree structure, with each sub-layer operating on distinct subsets of the input. The overall target function can be expressed as
\[
    f = \Phi \circ (f_1, \dots, f_N),
\]
where the composition function $\Phi$ hierarchically combines submodels via elementary operations (e.g., $+$, $\times$) or nonlinear transformations. An example of such a tree structure is shown in Panel~a of Figure~\ref{fig:physo_struct_workflow}.

This structure differs fundamentally from classical neural networks in that we propagate full Jacobian information, i.e. derivatives not only with respect to model parameters but also with respect to each input data point $\{(\mathbf{x}, y)^{\langle k \rangle}\}_{k < n_\text{samples}}$. Here, $\mathbf{x} \in \mathbb{R}^{n_x}$ and $y \in \mathbb{R}$ (i.e., $n_y = 1$). This level of differential tracking is essential: it enables training the composite model using a Levenberg–Marquardt (LM) optimization procedure, which in turn allows us to achieve effective learning with relatively few parameters, a regularization which enables us to have very accurate derivative estimates.

The appendix is organized as follows. In Section~\ref{subsec:fmls_single}, we first describe a single sub-layer and provide its derivatives with respect to both data and model parameters. In Section~\ref{subsec:fmls_tree}, we then enumerate all differential quantities required for evaluation and LM-based training, and give explicit formulas for their propagation throughout the composite tree.

\subsection{Single layer}
\label{subsec:fmls_single}

A single \texttt{NestyNet} layer is defined as:
\begin{equation}
    y = a \,\log\!\big(1 + \exp(K\mathbf{x} + b)\big),
\end{equation}
where $K \in \mathbb{R}^{h \times n_x}$ is a weight matrix, $b \in \mathbb{R}^h$ a bias vector, and $a \in \mathbb{R}^{n_y \times h}$ a scaling matrix. The set of trainable parameters is $\theta = \{K, b, a\} = \{\theta_i\}_{i<{n_\text{params}}}$.  

This parametrization admits closed-form expressions for both the Jacobian and Hessian w.r.t. the inputs. Denoting by $\sigma(\cdot)$ the logistic sigmoid and by $\sigma'(\cdot) = \sigma(\cdot)\,(1 - \sigma(\cdot))$ its derivative:
\begin{align}
    \nabla_{\mathbf{x}} y &= K^\top \!\left(a \,\sigma(K\mathbf{x} + b)\right), \\
    \frac{\partial^2 y}{\partial x_i \,\partial x_j} &= K^\top \!\left(a \,\sigma'(K\mathbf{x} + b)\right) K.
\end{align}

In addition, derivatives w.r.t. the model parameters $\{K, b, a\}$ can also trivially be written in closed form:
  
For the scaling matrix $a$:
\begin{equation}
    \frac{\partial y}{\partial a}
    = \log\!\big(1 + \exp(K\mathbf{x} + b)\big)^\top,
\end{equation}
with shape $\mathbb{R}^{n_y \times h}$, each entry $(i,j)$ corresponds to the sensitivity of output $y_i$ to the scaling parameter $a_{i,j}$.  

For the bias vector $b$:
\begin{equation}
    \frac{\partial y}{\partial b} = a \cdot \sigma(K\mathbf{x} + b),
\end{equation}
with shape $\mathbb{R}^{n_y \times h}$, describing how variations in each bias term $b_j$ influence each output $y_i$, modulated by the scaling matrix $a$.  

Finally, the derivative w.r.t. the weight matrix $K$ is
\begin{equation}
    \frac{\partial y}{\partial K} = \left(a \cdot \sigma(K\mathbf{x} + b)\right) \mathbf{x}^\top,
\end{equation}
with shape $\mathbb{R}^{n_y \times h \times n_x}$, each slice along the last dimension corresponding to the contribution of an input variable $x_i$ to the sensitivity of $y$ w.r.t. the weight entries in the $i$-th column of $K$.

\subsection{Propagating differential quantities within a composite tree}
\label{subsec:fmls_tree}

Let us consider an arbitrary node within the tree : $f_v \in \{f_i\}_{i=1}^N$. 

\begin{enumerate}[label=(\roman*)]
    \item \underline{Binary case:} If $f$ has two children, $f_{v_1}$ and $f_{v_2}$, combined via a binary operation $f_v = g(f_{v_1}, f_{v_2})$, $g$ can be either addition ($f_v = f_{v_1} + f_{v_2}$) or multiplication ($f_v = f_{v_1} . f_{v_2}$).
    \item \underline{Unary case:} If $f_v$ has a single child, $f_{v_1}$, it is of the form $f_v = g(f_{v_1})$, where $g$ is a nonlinear transformation. 
\end{enumerate}

Here we focus on cases where the composition function is : $g \in \{+, \times, \placeholder^{-1}, \placeholder^2, \sqrt{\placeholder}, \exp(\placeholder)\}$. For each of these operations, we derive closed-form propagation rules for the differential quantities required in our framework:

\begin{itemize}
    \item \ref{subsubsec:jac_hess} \textit{Jacobians and Hessians}
    \begin{itemize}
    \item Jacobians and Hessians w.r.t. inputs (for separability detection)
    \item Jacobians w.r.t. model parameters (for LM optimization)
    \end{itemize}
    
    I.e. Formulas for computing $J_{f_v}(\mathbf{x})$ from $J_{f_{v_1}}(\mathbf{x})$ (and $J_{f_{v_2}}(\mathbf{x})$ if applicable), and $H_{f_v}(\mathbf{x})$ from $H_{f_{v_1}}(\mathbf{x})$ (and $H_{f_{v_2}}(\mathbf{x})$).
    
    \item \ref{subsubsec:jvp} \textit{Jacobian-vector products (JVP)}
    
    I.e., $J_{f_v}(\mathbf{x}) \cdot v$ from $J_{f_{v_1}}(\mathbf{x}) \cdot v$ (and $J_{f_{v_2}}(\mathbf{x}) \cdot v$). 

    \item \ref{subsubsec:vjp} \textit{Vector-Jacobian products (VJP, adjoints)}
    
    I.e., propagate $\bar{f_v}$ down to compute $\bar{f_{v_1}}$ (and $\bar{f_{v_2}}$).

    \item \ref{subsubsec:diag}
    \textit{Diagonal of the Gauss–Newton matrix}
    
    I.e. The diagonal of $J_{f_v}^\top J_{f_v}$ w.r.t. model parameters from $\text{diag}(J_{f_{v_1}}^\top J_{f_{v_1}})$ (and $\text{diag}(J_{f_{v_2}}^\top J_{f_{v_2}})$).
    
\end{itemize}

For clarity, we denote by $\theta = \{\theta_i\}_{i < n_\text{params}}$ the set of all parameters across the entire composite tree, i.e., the union of the parameters from all layer instances described in Section~\ref{subsec:fmls_single}. The total number of parameters in the tree is $n_\text{params}$.

\subsubsection{Jacobians and Hessians}
\label{subsubsec:jac_hess}
Here we provide formulas for propagating Jacobians and Hessians throughout the composite tree. Depending on whether we want derivatives with respect to each input variable ($i < n_x$) or each model parameter ($i < n_\text{params}$), the dimensions of these quantities vary. For simplicity, we denote the second dimension (and third dimension for the Hessian) by $n_s$ to represent either $n_x$ or $n_\text{params}$ as appropriate. Then:
\begin{align}
J_{f_v}(\mathbf{x}) &\in \mathbb{R}^{n_\text{samples} \times n_s} \\
H_{f_v}(\mathbf{x}) &\in \mathbb{R}^{n_\text{samples} \times n_s \times n_s}
\end{align}

\begin{enumerate}[label=(\roman*)]
    \item \textit{Binary case:}
    \begin{itemize}
        \item {Additive case:} $f_v = f_{v_1} + f_{v_2}$
    \begin{align}
        J_{f_v} &= J_{f_{v_1}} + J_{f_{v_2}} \\
        H_{f_v} &= H_{f_{v_1}} + H_{f_{v_2}}
    \end{align}

        \item {Multiplicative case:} $f_v = f_{v_1} \cdot f_{v_2}$
    \begin{align}
        J_{f_v} &= J_{f_{v_1}} \otimes f_{v_2} + J_{f_{v_2}} \otimes f_{v_1} \\
        H_{f_v} &= H_{f_{v_1}} \otimes f_{v_2} + H_{f_{v_2}} \otimes f_{v_1} 
        + (J_{f_{v_1}})^\top \cdot J_{f_{v_2}} + (J_{f_{v_2}})^\top \cdot J_{f_{v_1}}
    \end{align}
    \end{itemize}

    \item \textit{Unary case:}
    
Here $g$ is univariate: $f_v = g(f_{v_1})$.

\begin{align}
    J_{f_v} &= J_{f_{v_1}} \, g'(f_{v_1}) \,,\\
    H_{f_v} &= H_{f_{v_1}} \, g'(f_{v_1}) + J_{f_{v_1}}^\top J_{f_{v_1}} \, g''(f_{v_1}) \,.
\end{align}

where $g'$ denotes the derivative of $g$ with respect to its input.

\end{enumerate}

\subsubsection{Jacobian-Vector Products (JVP)}
\label{subsubsec:jvp}

\newcommand{\jvpv}{\nu}

The Jacobian-vector product (JVP) encodes the directional derivative of $f_v$ along a vector $\jvpv \in \mathbb{R}^{n_x}$. It is defined as:
\begin{equation}
    D_{\jvpv} f_v = J_{f_v} \cdot \jvpv
\end{equation}
where $J_{f_v} \in \mathbb{R}^{\text{samples} \times n_x}$ and $D_{\jvpv} f_v \in \mathbb{R}^{n_\text{samples}}$.

\begin{enumerate}[label=(\roman*)]
    \item \textit{Binary case:}
    \begin{itemize}
        \item {Additive case:} $f_v = f_{v_1} + f_{v_2}$
        \begin{align}
            D_{\jvpv} f_v = D_{\jvpv} f_{v_1} + D_{\jvpv} f_{v_2}
        \end{align}

        \item {Multiplicative case:} $f_v = f_{v_1} \cdot f_{v_2}$
        \begin{align}
            D_{\jvpv} f_v = D_{\jvpv} f_{v_1} \cdot f_{v_2} + D_{\jvpv} f_{v_2} \cdot f_{v_1}
        \end{align}
    \end{itemize}

    \item \textit{Unary case:}
    
    Here $g$ is a univariate function: $f_v = g(f_{v_1})$. The JVP follows the chain rule:
    \begin{align}
        D_{\jvpv} f_v = g'\big(f_{v_1}\big) \cdot D_{\jvpv} f_{v_1}
    \end{align}
\end{enumerate}
\subsubsection{Vector-Jacobian Products (VJP, adjoints)}
\label{subsubsec:vjp}

The adjoint of a node $f_v$ encodes the sensitivity of the root node $f$ with respect to $f_v$, weighted by a vector $\omega \in \mathbb{R}^{n_\text{samples}}$:  
\begin{align}
    \bar{f_v} = \frac{\partial f}{\partial f_v} \, \omega
\end{align}
where $f$ is the output at the root of the tree, $f_v$ is the value at the current node, and $\omega$ is a vector representing the incoming sensitivity.

Unlike standard Jacobian propagation, adjoints propagate sensitivities \emph{top-down} through the tree. That is, given the adjoint of a parent node ${f_v}$, we want to compute the adjoint of a child node $f_{v_1}$ (which may have a sibling $f_{v_2}$ in the binary case).  

Formally, the adjoint of a child node can be expressed as a function of its parent:
\begin{align}
    \bar{f_{v_1}} = \frac{\partial f}{\partial f_{v_1}} \, \omega = \frac{\partial f}{\partial f_{v}}\frac{\partial f_v}{\partial f_{v_1}} \, \omega
                     = \frac{\partial f_v}{\partial f_{v_1}} \, \bar{f_v}.
\end{align}

\begin{enumerate}[label=(\roman*)]
    \item \textit{Binary parent:}
    \begin{itemize}
        \item {Additive parent:} $f_v = f_{v_1} + f_{v_2}$
        \begin{align}
            \bar{f_{v_1}} = \bar{f_v}, \quad \bar{f_{v_2}} = \bar{f_v}
        \end{align}

        \item {Multiplicative parent:} $f_v = f_{v_1} \cdot f_{v_2}$
        \begin{align}
            \bar{f_{v_1}} = \bar{f_v} \cdot f_{v_2}, \quad \bar{f_{v_2}} = \bar{f_v} \cdot f_{v_1}
        \end{align}
    \end{itemize}

    \item \textit{Unary parent:}
    Here $g$ is a univariate function: $f_v = g(f_{v_1})$. The adjoint propagates via the chain rule:
    \begin{align}
        \bar{f_{v_1}} = \bar{f_v} \cdot g'(f_{v_1}).
    \end{align}
\end{enumerate}

\subsubsection{Diagonal of the Gauss–Newton Matrix}
\label{subsubsec:diag}

The diagonal of the Gauss–Newton matrix is defined as
\begin{align}
    \text{diag}\left( J_{f_v}^\top J_{f_v} \right),
\end{align}
where $J_{f_v}$ is the Jacobian of $f_v$ with respect to all model parameters $\theta$ (across all layers). This diagonal encodes the squared sensitivities of the output with respect to each parameter. Importantly, for binary compositions, cross-terms of the form $\frac{\partial f_{v_1}}{\partial \theta_i} \cdot \frac{\partial f_{v_2}}{\partial \theta_i}$ vanish because each parameter $\theta_i$ belongs to exactly one child, either $f_{v_1}$ or $f_{v_2}$, but not both. This property allows efficient propagation of the diagonal without computing the full $(J^\top J) \in \mathbb{R}^{n_\text{samples} \times n_\text{params}}$.

\begin{enumerate}[label=(\roman*)]
    \item \textit{Binary parent:}
    \begin{itemize}
        \item {Additive parent:} $f_v = f_{v_1} + f_{v_2}$
        \begin{align}
            \text{diag}\left( J_{f_v}^\top J_{f_v} \right) 
            = \text{diag}\left( J_{f_{v_1}}^\top J_{f_{v_1}} \right) 
            + \text{diag}\left( J_{f_{v_2}}^\top J_{f_{v_2}} \right)
        \end{align}

        \item {Multiplicative parent:} $f_v = f_{v_1} \cdot f_{v_2}$
        \begin{align}
            \text{diag}\left( J_{f_v}^\top J_{f_v} \right) 
            = f_{v_2}^2 \cdot \text{diag}\left( J_{f_{v_1}}^\top J_{f_{v_1}} \right) 
            + f_{v_1}^2 \cdot \text{diag}\left( J_{f_{v_2}}^\top J_{f_{v_2}} \right)
        \end{align}
    \end{itemize}

    \item \textit{Unary parent:}  
    For a univariate function $g$, $f_v = g(f_{v_1})$, the diagonal propagates as
    \begin{align}
        \text{diag}\left( J_{f_v}^\top J_{f_v} \right) 
        = \big(g'(f_{v_1})\big)^2 \cdot \text{diag}\left( J_{f_{v_1}}^\top J_{f_{v_1}} \right).
    \end{align}
\end{enumerate}

\section{Composite \texttt{NestyNet} Training and Hyper-parameters}
\label{app:nesty_fit}

As detailed in Section~\ref{sec:method}, our approach involves fitting a composite tree of \texttt{NestyNet} layers. Here we summarize the key hyper-parameters and optimizer settings used.

For the Feynman benchmark, we sample $10{,}000$ points and split them equally into training and test sets, with a batch size of $5{,}000$.

Neural network parameters are stored in \texttt{float64} and initialized randomly with a scale of $0.1$. Each node in the tree uses a hidden layer of size $h=16$ with a single layer per node. If higher accuracy is required, we increase the hidden size to $h=48$ and use two layers per node. The model is trained for $5{,}000$ iterations using the Levenberg--Marquardt (LM) optimizer.

We employ a damped LM scheme with an initial damping $\lambda_0 = 10^2$, a decrease factor of $3$, an increase factor of $5$, and bounds $\lambda_{\text{min}} = 10^{-10}$ and $\lambda_{\text{max}} = 10^{12}$.

\section{Details about Reinforcement Learning-based Symbolic Regression}
\label{app:rl_sr}

We summarize here the reinforcement learning (RL) setup used for the symbolic regression (SR) stage of our method -- corresponding to panel~b of Figure~\ref{fig:physo_struct_workflow}. For completeness, we describe the priors, architecture, reward definition, and optimization strategy.

\textbf{Priors.} In addition to the structural prior that is the object of this study and the associated per-subexpression length prior, we employ several additional constraints to guide expression generation:

\begin{itemize}
    \item Maximum expression length of 50 tokens.
    \item Soft length prior: a Gaussian with mean $12$ and variance $\sigma^2=5$, encouraging concise expressions.
    \item Nested trigonometric operations are limited to two levels (e.g., forbidding $\cos(f \cdot t + \sin(x/x_0 + \tan(\placeholder)))$, but allowing $\cos(f \cdot t + \sin(x/x_0))$).
    \item Exponential and logarithmic operators cannot be self-nested (e.g., forbidding $e^{e^\placeholder}$).
    \item Inverse unary operations that cancel each other are forbidden (e.g., forbidding $e^{\log \placeholder}$).
    \item Dimensional analysis prior: ensures that generated expressions are dimensionally consistent.
\end{itemize}

When conflicting priors arise, the corresponding candidate expression is discarded.

\textbf{Architecture.} We use an LSTM-based policy network that observes the context around the next token to be generated. At each generation step, the network receives:

\begin{itemize}
    \item the parent and sibling tokens, along with their units,
    \item the previously sampled token,
    \item the required units for the next token, and
    \item the dangling number, i.e., the minimum number of remaining tokens required for a valid expression.
\end{itemize}

Based on this information, the LSTM outputs a categorical distribution over the token library and a hidden state that is passed to the next step. The distribution is then modified according to the priors described above. This process is repeated until a complete mathematical expression is sampled, as illustrated in Figure~\ref{fig:embedding}.

\textbf{Reward Function.}  
Once an expression is generated, free constants are optimized using \texttt{LBFGS} with automatic differentiation. The reward—representative of the fit quality—of a candidate expression $f$ is defined as
\begin{align}
    R(f) &= \frac{1}{1 + \text{NRMSE}(f)}, \\
    \text{NRMSE}(f) &= \frac{1}{\sigma_y} \sqrt{\frac{1}{n_\text{samples}} \sum_{k=1}^{n_\text{samples}} \big(y^{\langle k \rangle} - f(\mathbf{x}^{\langle k \rangle})\big)^2},
\end{align}
where $\sigma_y$ is the standard deviation of the target values. The reward is normalized to $[0,1]$, with $R=1$ indicating a perfect fit.

\textbf{Reinforcement Learning Optimization.}  
Policy gradients are approximated using the top $5\%$ of candidates, following the risk-seeking strategy of \citet{PetersenDSR}, inspired by \citet{risk_averse_rl}. Entropy regularization from \citet{SR_PG_improvements} is applied to encourage exploration, with weight $0.005$ and sequence-dependent decay $\gamma^t$ at step $t$, with $\gamma=0.7$. The training batch size is set to $10{,}000$, and parameters are updated using the Adam optimizer with a learning rate of $0.0025$.

\section{About Multiplicative Separability Detection in \texttt{AIF}}
\label{app:aif_mul_sep}

\corrb{The \texttt{AIF} method introduced in \citet{AIFeynman, AIFeynman2} aims to detect additive and multiplicative separability in data pairs $(\mathbf{x}, y)$ as a pre-processing step for symbolic regression (SR). \corrr{By uncovering separable structures of the form:}
\[
y = f(x_1, \dots, x_{n_x}) = f_1(x_1,\dots,x_j) \cdot f_2(x_{j+1},\dots,x_{n_x}),
\]
the SR problem can be recursively reduced to simpler subproblems. Although our approach shares the overarching objective of leveraging separability to reduce SR complexity, the underlying methodology and criteria differ fundamentally, resulting in a substantial performance gap between the two methods.}

\corrb{\textbf{Neural emulator}
In \texttt{AIF}, a multilayer perceptron (MLP) is first trained to approximate the target function, yielding an emulator $f_{\text{NN}}$ such that $y \approx f_{\text{NN}}(\mathbf{x})$. Separability tests are then carried out using this neural approximation. Our approach also uses a neural emulator, but replaces the MLP with \texttt{NestyNet}, which provides significantly more accurate derivative estimates (see Section~\ref{subsec:nestynet}). This is essential because our separability criteria explicitly rely on first- and second-order partial derivatives of $y$ with respect to the input variables (Section~\ref{subsec:sep}). These derivative-based criteria yield mathematically grounded conditions for multiplicative separability.}

\corrb{\textbf{\texttt{AIF} does not use derivatives for detecting multiplicative separability} This is the most important conceptual distinction. Although \citet{AIFeynman2} mention a derivative-based criterion (e.g.\ their Eq.~6), the \emph{actual} \texttt{AIF} implementation does \emph{not} use derivatives to assess multiplicative separability. Instead, it applies a heuristic based purely on neural emulator evaluations. This can be verified in their public implementation: see the function \texttt{check\_separability\_multiply} in
\gitlink{github.com/SJ001/AI-Feynman/blob/master/aifeynman/S_separability.py\#L213}{aifeynman/S\_separability.py} (Line 213).}

\corrb{\textbf{The \texttt{AIF} heuristic for multiplicative separability} When testing whether two groups of variables $\mathbf{x}_1$ and $\mathbf{x}_2$ are multiplicatively separable, \texttt{AIF} checks whether the emulator satisfies, approximately,
\[
f_{\text{NN}}(\mathbf{x}_1, \mathbf{x}_2)
\;\approx\;
f_{\text{NN}}(\mathbf{x}_1, \mathrm{med}(\mathbf{x}_2)) \,
f_{\text{NN}}(\mathrm{med}(\mathbf{x}_1), \mathbf{x}_2),
\]
that is, whether freezing each variable group at its median value yields factors whose product approximates the original prediction.}

\corrb{The score used in \texttt{AIF} is
\[
\epsilon_{\text{mul,AIF}}
= \underset{{y > 0.2 \cdot \max(y)}}{\operatorname{med}} 
\!\left(
2 \,\left|\, 
y - \frac{ f_{\text{NN}}(\mathbf{x}_1,\mathbf{x}_2) }{
f_{\text{NN}}(\mathbf{x}_1,\mathrm{med}(\mathbf{x}_2))\,
f_{\text{NN}}(\mathrm{med}(\mathbf{x}_1),\mathbf{x}_2)}
\right|
\right).
\]
Unlike our metric, this heuristic does not derive from the mathematical definition of multiplicative separability; it depends heavily on the emulator’s behavior under variable freezing and therefore exhibits inconsistent performance.}

\corrb{\textbf{Performance of \texttt{AIF} on multiplicative separability} The limitations of this heuristic are evident when evaluated on test cases where \texttt{AIF} often fails to recover multiplicative structure except in trivially simple cases. This is notably reflected by its performance on the Feynman Benchmark (Fig.~\ref{fig:SRBench}). }

\corrb{We further tested \texttt{AIF} on 12 synthetic multiplicatively separable equations (each with $1000$ samples uniformly drawn in $[0.1, 1]$) and compared its results with our derivative-based criterion in Table~\ref{table:physo_vs_aif}. For fairness, only additive and multiplicative separability tests were enabled in both methods. The results confirm that \texttt{AIF} succeeds only in trivial scenarios (e.g.\ linear or two-variable cases), while our method recovers the correct separability across all tested equations.}

\corrb{\textbf{\texttt{AIF} cannot return true negatives} Finally, it is important to note that \texttt{AIF} was developed alongside—and for—the Feynman Benchmark, where all target functions are known \emph{a priori} to be separable. Consequently, \texttt{AIF} always returns a separability type: it computes scores for all separability hypotheses and selects the one with the smallest error, regardless of whether the data are truly separable. This design makes \texttt{AIF} unsuitable for real-world data where no separability may exist.}

\corrb{In principle, \texttt{AIF} cannot assert the \emph{absence} of separability, a limitation that may lead to false positives. To remain conservative in our comparison, we consider \texttt{AIF} to have failed only when it assigns a better score to additive separability on data that are in fact multiplicatively separable. Even under this generous criterion, \texttt{AIF} performs poorly.} \corrr{We do not report \texttt{AIF} results on the non-separable challenges of our benchmark (Table~\ref{table:sepbench_summary}), since its selection rule guarantees a reported separability on every such case, the comparison would be made uninformative.}

\begin{table}[]
\begin{center}
\begin{tabular}{ll|cc}
\rowcolor[HTML]{EFEFEF} 
\# & Test case                                                                 & \textbf{Ours} & \texttt{AIF} \\ \hline
1  & $y = x_1 x_2$                                                             & \gcheck       & \gcheck      \\
\rowcolor[HTML]{EFEFEF} 
2  & $y = e^{-x_1} \cdot x_2$                                                  & \gcheck       & \gcheck      \\
3  & $y = \cos\left(x_1\right) \cdot \arctan\left(\frac{1}{x_2}\right)$        & \gcheck       & \gcheck      \\
\rowcolor[HTML]{EFEFEF} 
4  & $y = \cos\left(\frac{1}{x_1}\right) \cdot \sin\left(\frac{1}{x_2}\right)$ & \gcheck       &              \\
5  & $y = \cos(x_1 x_2) \cdot \frac{1}{x_3}$                                   & \gcheck       &              \\
\rowcolor[HTML]{EFEFEF} 
6  & $y = e^{-x_1 x_2} \tan(x_3)$                                              & \gcheck       &              \\
7  & $y = (x_1 + x_2) \cdot \cos(x_3 x_4)$                                     & \gcheck       &              \\
\rowcolor[HTML]{EFEFEF} 
8  & $y = (x_1 + x_2) \cdot \frac{1}{x_3 + x_4}$                               & \gcheck       &              \\
9  & $y = (x_1 + x_2) \cdot (x_3 + x_4)$                                       & \gcheck       & \gcheck      \\
\rowcolor[HTML]{EFEFEF} 
10 & $y = \frac{x_1}{x_2} \cdot \frac{x_3}{x_4}$                               & \gcheck       &              \\
11 & $y = (x_1 + x_2)^2  \cdot (x_3 + x_4)^2$                                  & \gcheck       &              \\
\rowcolor[HTML]{EFEFEF} 
12 & $y = \cos(x_1 + x_2) \cdot \log(x_3 + x_4)$                               & \gcheck       &             
\end{tabular}
\caption{\corrb{\textbf{\texttt{AIF}'s limitations in multiplicative separability detection.} Comparison of multiplicative separability detection performances on synthetic data from 12 test equations. Our derivative-based criterion correctly identifies multiplicative separability in all cases, whereas \texttt{AIF} succeeds only in the simplest scenarios, predominantly those involving two variables or near-linear structures.}}
\label{table:physo_vs_aif}
\end{center}
\end{table}

\section{Separability Benchmark}
\label{app:sepbench}

\corrb{\textbf{Separability Detection Benchmark} We introduce a benchmark specifically designed to evaluate separability detection methods. The goal is to determine, given a dataset $\{\mathbf{x}, y\}$, whether it can be decomposed according to distinct partitions of input variables. That is, instead of modeling $y = f(\mathbf{x})$, the target may be representable as $y = f_a(\mathbf{x}_1) + f_b(\mathbf{x}_2)$ or $y = f_a(\mathbf{x}_1) \cdot f_b(\mathbf{x}_2)$, where $\mathbf{x}_1$ and $\mathbf{x}_2$ are disjoint subsets of $\mathbf{x}$.}  

\corrb{The benchmark comprises 24 challenges:  
\begin{itemize}
    \item Some exhibit additive separability, while others are multiplicatively separable.
    \item Certain separabilities are embedded within nonlinear transformations $g(\cdot)$.
    \item Some challenges contain no separability, ensuring that methods can correctly detect its absence.
\end{itemize}}

\corrb{For each challenge, a ground-truth equation is used to generate a synthetic dataset. The task is to recover, using only the dataset, whether a separability exists between subsets of input variables. We expect this benchmark to serve as a valuable tool for the community, providing a standardized way to evaluate separability detection methods. Table \ref{table:sepbench_results} summarizes each challenge and reports our method’s recovery rates.}

\corrb{\textbf{Protocol}  
For each challenge, we generate $10{,}000$ samples with input values drawn uniformly from the interval $[0.1, 2]$. Gaussian noise is added to the output $y$ as follows:}
\corrb{\begin{equation}
y_\text{noisy} = y + \epsilon, \quad \epsilon \sim \mathcal{N}\Big(0, \gamma \, \sqrt{\frac{1}{N} \sum_{i=1}^{N} y_i^2} \,\Big),
\end{equation}}
\corrb{where $N$ is the number of samples and $\gamma$ specifies the fractional noise level. Each challenge is evaluated at four noise levels ($0\%$, $1\%$, $5\%$, and $10\%$) and repeated across four random seeds.}

\corrb{\textbf{Separability Threshold}  
As described in Sub-section \ref{subsec:sep}, our separability detection relies on three quantities that become negligible when a true separation exists. To assess this negligibility, we defined threshold values $\epsilon_{\text{add}}$, $\epsilon_{\text{mul}}$, and $\epsilon_{\beta_{\text{mad}}}$, below which the criteria are considered satisfied and provided their values for noiseless scenarios in Table \ref{tab:thresholds}.} 

\corrb{In the presence of noise, these thresholds are relaxed proportionally to the observed noise level, as it is normal for quantities to appear only approximately negligible. We estimate the effective noise by evaluating the fit quality of our neural emulator $f_\text{NN}$, which is also used to compute derivatives, using the root mean squared error (RMSE) on the dataset $y$. The adaptive thresholds are then given by:}

\corrb{\begin{equation}
    \epsilon = \min\big(\alpha \cdot \text{RMSE} + \epsilon_\text{base}, \ \epsilon_\text{max}\big)
\end{equation}}

\corrb{Here, $\epsilon_\text{base}$ is the base threshold from Table \ref{tab:thresholds}, $\epsilon_\text{max}$ is the maximum allowed relaxation, and $\alpha$ is a tunable coefficient controlling sensitivity to noise. The RMSE is computed as:}

\corrb{\begin{equation}
    \text{RMSE} = \sqrt{\frac{1}{N} \sum_{i=1}^{N} \big(f_\text{NN}(\mathbf{x}_i) - y_i\big)^2}.
\end{equation}}

\corrb{We optimize the adaptive threshold parameters using a Newton-based optimization scheme, resulting in $\alpha = 4$ and $\epsilon_\text{max} = 0.1$, which we found to balance sensitivity and robustness effectively across our benchmark.}

\corrb{\textbf{Computational cost.} Each separability test, including training the neural emulator and analyzing its derivatives, requires approximately 5 minutes per test when run on 16 cores of an AMD EPYC 7532 CPU.}

\begin{table}[!htbp]
\centering
\resizebox{0.95\textwidth}{!}{
\begin{tabular}{cc|ccc|cccc}
\rowcolor[HTML]{EFEFEF} 
\multicolumn{2}{c|}{\cellcolor[HTML]{EFEFEF}} &
  \cellcolor[HTML]{EFEFEF} &
  \cellcolor[HTML]{EFEFEF} &
  \cellcolor[HTML]{EFEFEF} &
  \multicolumn{4}{c}{\cellcolor[HTML]{EFEFEF}Noise} \\
\rowcolor[HTML]{EFEFEF} 
\multicolumn{2}{c|}{\multirow{-2}{*}{\cellcolor[HTML]{EFEFEF}Separability}} &
  \multirow{-2}{*}{\cellcolor[HTML]{EFEFEF}\#} &
  \multirow{-2}{*}{\cellcolor[HTML]{EFEFEF}Data} &
  \multirow{-2}{*}{\cellcolor[HTML]{EFEFEF}Ground Truth} &
  0 \% &
  1 \% &
  5 \% &
  10 \% \\ \hline
\cellcolor[HTML]{EFEFEF} &
  \cellcolor[HTML]{EFEFEF} &
  1 &
  \(x_{1} + x_{2}\) &
  \(f_{a}{\left(x_{1} \right)} + f_{b}{\left(x_{2} \right)}\) &
  100 &
  100 &
  100 &
  100 \\
\rowcolor[HTML]{EFEFEF} 
\cellcolor[HTML]{EFEFEF} &
  \cellcolor[HTML]{EFEFEF} &
  2 &
  \(x_{1} x_{2} + x_{3} x_{4}\) &
  \(f_{a}{\left(x_{1},x_{2} \right)} + f_{b}{\left(x_{3},x_{4} \right)}\) &
  100 &
  100 &
  100 &
  100 \\
\cellcolor[HTML]{EFEFEF} &
  \cellcolor[HTML]{EFEFEF} &
  3 &
  \(\left(x_{1} - x_{2}\right)^{2} + \left(x_{3} - x_{4}\right)^{2}\) &
  \(f_{a}{\left(x_{1},x_{2} \right)} + f_{b}{\left(x_{3},x_{4} \right)}\) &
  100 &
  100 &
  100 &
  100 \\
\rowcolor[HTML]{EFEFEF} 
\cellcolor[HTML]{EFEFEF} &
  \multirow{-4}{*}{\cellcolor[HTML]{EFEFEF}$f_a + f_b$} &
  4 &
  \(x_{2} e^{- x_{1}} + \sin{\left(x_{3} x_{4} \right)}\) &
  \(f_{a}{\left(x_{1},x_{2} \right)} + f_{b}{\left(x_{3},x_{4} \right)}\) &
  100 &
  25 &
  0 &
  0 \\
\cellcolor[HTML]{EFEFEF} &
   &
  5 &
  \(x_{1} x_{2}\) &
  \(f_{a}{\left(x_{1} \right)} f_{b}{\left(x_{2} \right)}\) &
  100 &
  100 &
  100 &
  100 \\
\cellcolor[HTML]{EFEFEF} &
   &
  \cellcolor[HTML]{EFEFEF}6 &
  \cellcolor[HTML]{EFEFEF}\(\frac{x_{1}}{x_{2}}\) &
  \cellcolor[HTML]{EFEFEF}\(f_{a}{\left(x_{1} \right)} f_{b}{\left(x_{2} \right)}\) &
  \cellcolor[HTML]{EFEFEF}100 &
  \cellcolor[HTML]{EFEFEF}75 &
  \cellcolor[HTML]{EFEFEF}100 &
  \cellcolor[HTML]{EFEFEF}75 \\
\cellcolor[HTML]{EFEFEF} &
   &
  7 &
  \(\frac{x_{1} + x_{2}}{x_{3} + x_{4}}\) &
  \(f_{a}{\left(x_{1},x_{2} \right)} f_{b}{\left(x_{3},x_{4} \right)}\) &
  100 &
  100 &
  0 &
  0 \\
\cellcolor[HTML]{EFEFEF} &
   &
  \cellcolor[HTML]{EFEFEF}8 &
  \cellcolor[HTML]{EFEFEF}\(\left(x_{1} + x_{2} + x_{3}\right) \left(x_{4} + x_{5} + x_{6}\right)\) &
  \cellcolor[HTML]{EFEFEF}\(f_{a}{\left(x_{1},x_{2},x_{3} \right)} f_{b}{\left(x_{4},x_{5},x_{6} \right)}\) &
  \cellcolor[HTML]{EFEFEF}100 &
  \cellcolor[HTML]{EFEFEF}100 &
  \cellcolor[HTML]{EFEFEF}100 &
  \cellcolor[HTML]{EFEFEF}50 \\
\cellcolor[HTML]{EFEFEF} &
   &
  9 &
  \(x_{2} e^{- x_{1}}\) &
  \(f_{a}{\left(x_{1} \right)} f_{b}{\left(x_{2} \right)}\) &
  100 &
  100 &
  100 &
  100 \\
\cellcolor[HTML]{EFEFEF} &
   &
  \cellcolor[HTML]{EFEFEF}10 &
  \cellcolor[HTML]{EFEFEF}\(x_{1} x_{2}^{2}\) &
  \cellcolor[HTML]{EFEFEF}\(f_{a}{\left(x_{1} \right)} f_{b}{\left(x_{2} \right)}\) &
  \cellcolor[HTML]{EFEFEF}100 &
  \cellcolor[HTML]{EFEFEF}100 &
  \cellcolor[HTML]{EFEFEF}100 &
  \cellcolor[HTML]{EFEFEF}75 \\
\cellcolor[HTML]{EFEFEF} &
   &
  11 &
  \(e^{- x_{1}} \cos{\left(x_{2} + x_{3} \right)}\) &
  \(f_{a}{\left(x_{1} \right)} f_{b}{\left(x_{2},x_{3} \right)}\) &
  100 &
  100 &
  100 &
  100 \\
\cellcolor[HTML]{EFEFEF} &
   &
  \cellcolor[HTML]{EFEFEF}12 &
  \cellcolor[HTML]{EFEFEF}\(x_{1} \log{\left(x_{2} + x_{3} \right)}\) &
  \cellcolor[HTML]{EFEFEF}\(f_{a}{\left(x_{1} \right)} f_{b}{\left(x_{2},x_{3} \right)}\) &
  \cellcolor[HTML]{EFEFEF}100 &
  \cellcolor[HTML]{EFEFEF}100 &
  \cellcolor[HTML]{EFEFEF}100 &
  \cellcolor[HTML]{EFEFEF}100 \\
\cellcolor[HTML]{EFEFEF} &
   &
  13 &
  \(\frac{e^{- x_{1}}}{x_{2} + x_{3}}\) &
  \(f_{a}{\left(x_{1} \right)} f_{b}{\left(x_{2},x_{3} \right)}\) &
  100 &
  100 &
  50 &
  0 \\
\cellcolor[HTML]{EFEFEF} &
   &
  \cellcolor[HTML]{EFEFEF}14 &
  \cellcolor[HTML]{EFEFEF}\(\log{\left(x_{3} + x_{4} \right)} \cos{\left(x_{1} + x_{2} \right)}\) &
  \cellcolor[HTML]{EFEFEF}\(f_{a}{\left(x_{1},x_{2} \right)} f_{b}{\left(x_{3},x_{4} \right)}\) &
  \cellcolor[HTML]{EFEFEF}100 &
  \cellcolor[HTML]{EFEFEF}100 &
  \cellcolor[HTML]{EFEFEF}100 &
  \cellcolor[HTML]{EFEFEF}100 \\
\multirow{-15}{*}{\cellcolor[HTML]{EFEFEF}\begin{tabular}[c]{@{}c@{}}Direct \\ separability\end{tabular}} &
  \multirow{-11}{*}{$f_a \cdot f_b$} &
  15 &
  \(\left(x_{1} + x_{2}\right)^{2} \left(x_{3} + x_{4}\right)^{2}\) &
  \(f_{a}{\left(x_{1},x_{2} \right)} f_{b}{\left(x_{3},x_{4} \right)}\) &
  100 &
  100 &
  100 &
  100 \\ \hline
\rowcolor[HTML]{EFEFEF} 
\cellcolor[HTML]{EFEFEF} &
  \cellcolor[HTML]{EFEFEF} &
  16 &
  \(\cos{\left(x_{1} + x_{2} \right)}\) &
  \(\cos{\left(f_{a}{\left(x_{1} \right)} + f_{b}{\left(x_{2} \right)} \right)}\) &
  100 &
  75 &
  100 &
  25 \\
\cellcolor[HTML]{EFEFEF} &
  \cellcolor[HTML]{EFEFEF} &
  17 &
  \(\left(x_{1} + x_{2}\right)^{2}\) &
  \(\left(f_{a}{\left(x_{1} \right)} + f_{b}{\left(x_{2} \right)}\right)^{2}\) &
  100 &
  100 &
  100 &
  75 \\
\rowcolor[HTML]{EFEFEF} 
\cellcolor[HTML]{EFEFEF} &
  \cellcolor[HTML]{EFEFEF} &
  18 &
  \(\sqrt{x_{1} + x_{2}}\) &
  \(\sqrt{f_{a}{\left(x_{1} \right)} + f_{b}{\left(x_{2} \right)}}\) &
  100 &
  75 &
  25 &
  0 \\
\cellcolor[HTML]{EFEFEF} &
  \cellcolor[HTML]{EFEFEF} &
  19 &
  \(\sqrt{\left(x_{1} + x_{2}\right)^{2} + \left(x_{3} + x_{4}\right)^{2}}\) &
  \(\sqrt{f_{a}{\left(x_{1},x_{2} \right)} + f_{b}{\left(x_{3},x_{4} \right)}}\) &
  100 &
  100 &
  100 &
  100 \\
\rowcolor[HTML]{EFEFEF} 
\cellcolor[HTML]{EFEFEF} &
  \multirow{-5}{*}{\cellcolor[HTML]{EFEFEF}$g(f_a + f_b)$} &
  20 &
  \(\sqrt{x_{1}^{2} + x_{2}^{2}}\) &
  \(\sqrt{f_{a}{\left(x_{1} \right)} + f_{b}{\left(x_{2} \right)}}\) &
  100 &
  100 &
  75 &
  100 \\
\multirow{-6}{*}{\cellcolor[HTML]{EFEFEF}\begin{tabular}[c]{@{}c@{}}Nested \\ separability\end{tabular}} &
  $g(f_a \cdot f_b)$ &
  21 &
  \(\cos{\left(x_{1} x_{2} \right)}\) &
  \(\cos{\left(f_{a}{\left(x_{1} \right)} f_{b}{\left(x_{2} \right)} \right)}\) &
  100 &
  100 &
  50 &
  50 \\ \hline
\rowcolor[HTML]{EFEFEF} 
\multicolumn{2}{c|}{\cellcolor[HTML]{EFEFEF}} &
  22 &
  \(x_{1} \log{\left(x_{1} + x_{2} \right)}\) &
  \(f{\left(x_{1},x_{2} \right)}\) &
  100 &
  100 &
  100 &
  100 \\
\multicolumn{2}{c|}{\cellcolor[HTML]{EFEFEF}} &
  23 &
  \(x_{3} + \frac{\cos{\left(x_{1} + x_{2} \right)}}{x_{2} + x_{3}}\) &
  \(f{\left(x_{1},x_{2},x_{3} \right)}\) &
  100 &
  100 &
  100 &
  100 \\
\rowcolor[HTML]{EFEFEF} 
\multicolumn{2}{c|}{\multirow{-3}{*}{\cellcolor[HTML]{EFEFEF}No separability}} &
  24 &
  \(\frac{\sqrt{\frac{x_{1}^{2}}{x_{2}^{2}} + 1}}{\frac{x_{1} \cos{\left(x_{3} \right)}}{x_{2}} + 1}\) &
  \(f{\left(x_{1},x_{2},x_{3} \right)}\) &
  100 &
  100 &
  100 &
  100 \\ \hline
 &
   &
   &
   &
   &
  \textbf{100.0} &
  \textbf{93.8} &
  \textbf{78.3} &
  \textbf{76.5}
\end{tabular}
} 
\caption{\corrb{\textbf{Separability benchmark.} The benchmark comprises 24 challenges, including additive and multiplicative separabilities, potentially nested within nonlinear functions, as well as cases with no separability to assess false-positive resilience. The goal of each challenge is to recover the correct separability (ground-truth column) from data samples generated from the equation in the data column at various noise levels. Recovery performance of our method is reported in \% under various noise levels.}}
\label{table:sepbench_results}
\end{table}

\section{Feynman Benchmark}
\label{app:feynman}

\corrb{We evaluated our method on the Feynman benchmark, which comprises \corrr{116} equations (mainly sourced from the \textit{Feynman Lectures on Physics} \citep{feynmanlectures}) to be exactly recovered from their associated data. This benchmark was initially introduced by \cite{AIFeynman} and subsequently standardized and formalized through the widely used \texttt{SRBench} framework \citep{SRBench}.}

\corrb{\textbf{Protocol.} We strictly follow the protocol outlined in \citep{SRBench}, excluding challenges I.26.2, I.30.5, II.11.17, and test\_10, leaving a total of 116 challenges for evaluation. Comparisons with baseline methods were performed only on these selected challenges. Exact symbolic recovery was assessed using \texttt{SymPy}'s \citep{sympy} equivalence checking.} To ensure consistency, we used the same hyper-parameters across all challenges. We performed a recursive structure analysis to identify separable components, including ones potentially nested in nonlinearities $g_{\text{NL}} \in \{\placeholder^{-1}, \placeholder^2, \sqrt{\placeholder}, \exp, \log, \cos\}$. The detected structure was then used as a prior for RL-based symbolic regression, permitting the operators $\{ +, -, \times, /, 1/\placeholder, \sqrt{\placeholder}, \placeholder^2, -{\placeholder}, \exp, \log, \cos, \sin \}$ and two dimensionless free constants plus a constant equal to one, $\{\theta_1, \theta_2, 1\}$ for composing trial expressions. We strictly followed the established benchmarking protocol, using datasets of 10,000 points and limiting the maximum number of expression evaluations per challenge to 1 million.

\corrr{\textbf{Noise levels.} Following the \texttt{SRBench} convention, the full benchmark was run at four target-noise levels: $0\%$, $0.1\%$, $1\%$ and $10\%$. Gaussian noise is applied to the target variable only, with a standard deviation set to the specified fraction of the root-mean-square of $y$ over the dataset, so that the noise level is expressed relative to the signal's own scale. The same noise realisation is seen by both stages of the pipeline: structure discovery operates on the noisy data, and its output---correct, absent, or incorrect---is passed unchanged to the symbolic regression search, so the reported recovery rates reflect the compounded effect of degraded detection and degraded search rather than either in isolation. Fit quality ($R^2$) is evaluated on noiseless held-out data, as prescribed by the benchmark, so that a method is not rewarded for fitting the noise. Baseline results at matching noise levels are taken from \citep{SRBench} and \citep{uDSR_DSRbased}.}

\textbf{Computational Cost}  
The pre-processing structure analysis requires $\sim$ 5 minutes to train a composite \texttt{NestyNet} and assess separability\footnote{\corrb{For an individual separability test, we evaluate derivative-based metrics for all variable pairs, giving $O({n_x}^2)$ complexity for ${n_x}$ input variables. For ${n_x} \le 10$ this means $\le 100$ Hessian checks, all performed in inference mode which is computationally inexpensive compared to other steps of the method}} on an Nvidia GV100. Depending on the problem dimensionality and the number of separabilities identified, the total analysis time varies substantially \corrb{from $\sim$1 to $\sim$24 hours}, averaging about 4 hours per Feynman benchmark case. 
For RL-based SR, the dominant cost—as is common in trial-and-error SR—lies in free constant fitting for evaluating candidate expressions. This step is more efficient on CPUs and thus primarily CPU-bound. On the Feynman benchmark, a typical case takes about \corrb{4 hours} when utilizing all cores of an Intel Xeon W-2155 CPU.

\section{Standard MLP Emulator Training Details for Ablation Studies}
\label{app:mlp_ablation}

\corrr{For the ablation study evaluating the impact of \texttt{NestyNet} (Table \ref{table:ablations} -- ablation 5), we replace the compact Levenberg--Marquardt-optimized emulator with a standard multilayer perceptron (MLP). In accordance with the fair comparison parameters described in Section~\ref{sec:method}, the standard dense network is configured with $\sim 10^3$ parameters (against $\sim 10^2$ for \texttt{NestyNet}), the exact count depending on input dimensionality, scaling up the hidden dimensions to ensure it achieves an equivalent test set fit quality ($R^2 > 0.999$).}

\corrr{The MLP consists of two hidden layers with $64$ units each, utilizing smooth nonlinear activations (\texttt{Tanh}) to allow stable first- and second-order derivative estimation via backpropagation. It is trained using the \texttt{Adam} optimizer with a learning rate of $10^{-3}$, a batch size of $500$, and early stopping triggered when validation loss plateaus for $50$ consecutive epochs.}

\section{Detailed Analysis of Structural Misdetections (Regime C)}
\label{app:bucket_c}

\corrr{To evaluate the failure modes of our pipeline, Table~\ref{table:_bucket_c_list} isolates the $15$ Feynman equations where our structure discovery module returned an incorrect skeleton (Regime C) at $0\%$ noise. Because these equations represent cases where structural guidance is erroneous, this subset provides a direct stress-test of our soft inductive bias.}

\corrr{While hard-constraint methods like \texttt{AI Feynman} suffer severe expression bloat when misdirected (averaging $228.3$ nodes per solution), our approach maintains a compact average expression length of $14.3$ nodes. Furthermore, our exact recovery rate ($26.7\%$) and mean $R^2$ ($0.874$) remain virtually identical to the unguided search (\texttt{RL-only}, $26.7\%$ and $0.881$), matching its performance with the exact same number of symbolic recoveries ($4$ out of $15$ equations). The slight difference in mean $R^2$ simply stems from a minor loss in effective exploration budget, as a fraction of search steps is initially allocated to evaluating the misidentified prior before reverting to standard search. Overall, this confirms that our soft prior mechanism successfully prevents misdirection, allowing the search backend to safely ignore flawed guidance and fall back to baseline RL search capabilities.}

\begin{sidewaystable}[h!p]
\centering
\scriptsize
\resizebox{\textwidth}{!}{%
\begin{tabular}{ll l ccc ccc ccc ccc}
\toprule
 &  &  & \multicolumn{3}{c}{\textbf{This work (RL + Struct. Analysis)}} & \multicolumn{3}{c}{RL-only} & \multicolumn{3}{c}{DSR} & \multicolumn{3}{c}{AI Feynman} \\
\cmidrule(lr){4-6} \cmidrule(lr){7-9} \cmidrule(lr){10-12} \cmidrule(lr){13-15}
Equation & True Structure & Detected Structure & Recov. & $R^2$ & Size & Recov. & $R^2$ & Size & Recov. & $R^2$ & Size & Recov. & $R^2$ & Size \\
\midrule
I.12.11 & $q \left(E_f + B v \theta\right)$ & $\left(f\left(q,B,v,\theta\right) + E_f\right)$ & \gcheck & 1.000 & 9 & \gcheck & 1.000 & 9 & \gcheck & 0.960 & 10 & \gcheck & 1.000 & 9 \\
\rowcolor[HTML]{EFEFEF}
I.41.16 & $c f\left(\omega,T,h,k_B\right)$ & $\left(f\left(\omega,T,k_B,c\right) + h\right)$ &  & 0.995 & 10 &  & 0.995 & 10 &  & 0.864 & 10 &  & 1.000 & 57 \\
II.2.42 & $\kappa A d \left(T_{1} + T_{2}\right)$ & $\left(f\left(\kappa,T_{1},T_{2},A\right) + d\right)$ & \gcheck & 1.000 & 11 & \gcheck & 1.000 & 11 & \gcheck & 0.911 & 13 & \gcheck & 1.000 & 11 \\
\rowcolor[HTML]{EFEFEF}
II.21.32 & $q \epsilon r \frac{1}{v c}$ & $\left(f\left(q,\epsilon,r,v\right) + c\right)$ &  & 0.985 & 18 &  & 0.991 & 15 &  & 0.922 & 19 & \gcheck & 1.000 & 17 \\
II.34.29b & $g h J_z \mu B$ & $\left(\left(\left(f\left(g,h\right) + J_z\right) + \mu\right) + B\right)$ & \gcheck & 1.000 & 9 & \gcheck & 1.000 & 9 &  & 0.869 & 16 & \gcheck & 0.900 & 9 \\
\rowcolor[HTML]{EFEFEF}
II.35.21 & $n_{\rho} f\left(\mu,B,k_B,T\right)$ & $\left(\left(f\left(n_{\rho},\mu,B\right) + k_B\right) + T\right)$ &  & 0.966 & 11 &  & 0.996 & 24 &  & 0.857 & 12 &  & 0.998 & 356 \\
III.9.52 & $p_{d} E_f h f\left(t,\omega,\omega_{0}\right)$ & $\left(\left(f\left(p_{d},E_f,t,h\right) + \omega\right) + \omega_{0}\right)$ &  & 0.419 & 18 &  & 0.423 & 16 &  & 0.315 & 12 &  & 0.000 & 326 \\
\rowcolor[HTML]{EFEFEF}
III.13.18 & $E_{n} d k h$ & $\left(\left(E_{n} + f\left(d,k\right)\right) + h\right)$ & \gcheck & 1.000 & 10 & \gcheck & 1.000 & 10 &  & 0.905 & 21 & \gcheck & 0.875 & 10 \\
3.55 Goldstein & $f\left(m,k_{G},L,E_{n},\theta_{1},\theta_{2}\right)$ & $\left(\left(f\left(m,L,\theta_{1},\theta_{2}\right) + E_{n}\right) + k_{G}\right)$ &  & 0.303 & 7 &  & 0.305 & 7 &  & 0.586 & 11 &  & 0.887 & 499 \\
\rowcolor[HTML]{EFEFEF}
Friedman Equation & $\sqrt{\left(f\left(G,\rho\right) + f\left(\alpha,c,d\right)\right)}$ & $\left(f\left(G,\rho,\alpha,c\right) + d\right)$ &  & 0.999 & 15 &  & 0.999 & 15 &  & 0.939 & 7 &  & 0.999 & 140 \\
4.60' Jackson & $E_f \theta f\left(r,d,\alpha\right)$ & $\left(\left(E_f + f\left(\theta,r,d\right)\right) + \alpha\right)$ &  & 0.631 & 13 &  & 0.670 & 13 &  & 0.415 & 14 &  & 0.001 & 31 \\
\rowcolor[HTML]{EFEFEF}
8.56 Goldstein & $f\left(m,c,p,q,\vec{A},V\right)$ & $\left(\left(\left(\left(f\left(m,c\right) + q\right) + \vec{A}\right) + p\right) + V\right)$ &  & 0.984 & 18 &  & 0.988 & 20 &  & 0.911 & 14 &  & 0.833 & 816 \\
15.2.1 Weinberg & $G \left(H_{G} + k_{f} r c\right)$ & $\left(\left(f\left(G,H_{G}\right) + f\left(r,c\right)\right) + k_{f}\right)$ &  & 0.913 & 20 &  & 0.913 & 20 &  & 0.741 & 12 &  & 0.997 & 157 \\
\rowcolor[HTML]{EFEFEF}
15.2.2 Weinberg & $G f\left(k_{f},r,H_{G},\alpha,c\right)$ & $\left(\left(f\left(G,H_{G},\alpha,c\right) + k_{f}\right) + r\right)$ &  & 0.952 & 18 &  & 0.956 & 21 &  & 0.785 & 13 &  & 0.994 & 974 \\
Klein-Nishina (13.132 Schwarz) & $\alpha h m c f\left(\omega,\omega_{0},\beta\right)$ & $\left(\omega_{0} \left(\left(f\left(\omega,\alpha,m\right) + h\right) + c\right) + \beta\right)$ &  & 0.967 & 27 &  & 0.976 & 30 &  & 0.206 & 16 &  & 0.003 & 12 \\
\midrule
\multicolumn{3}{l}{\textbf{Mean / Overall}} & 26.7\% & 0.874 & 14.3 & 26.7\% & \textbf{0.881} & 15.3 & 10.0\% & 0.746 & 13.4 & \textbf{31.8\%} & 0.766 & 228.3 \\
\multicolumn{3}{l}{\textbf{Median}} & --- & 0.984 & 13.0 & --- & 0.991 & 15.0 & --- & 0.864 & 12.6 & --- & \textbf{0.994} & 57.4 \\
\bottomrule
\end{tabular}
}
\caption{\corrr{\textbf{Structure detection failures on the Feynman equations (Regime C): soft priors prevent fitting penalties and expression bloat.} Per-equation breakdown across the $15$ Feynman equations where structure discovery identified an incorrect skeleton at $0\%$ noise. Best results per summary column are bolded. Despite operating under an erroneous prior, our framework closely tracks the unguided baseline (\texttt{RL-only}) across recovery, $R^2$, and expression length, avoiding the extreme expression bloat seen in \texttt{AI Feynman} (baseline data from \citep{SRBench}).}}
\label{table:_bucket_c_list}
\end{sidewaystable}

\newpage
\section{Case Study: Structure Discovery on Cosmology Data}
\label{app:cosmo}

\corrr{The Feynman benchmark provides exact symbolic ground truth, which is well suited to measuring recovery but does not indicate whether the method finds meaningful structure when no closed form is known. This appendix reports an end-to-end case study applying our structure-discovery pipeline to real scientific data.}

\corrr{\textbf{Setting.} Cosmological simulators are computationally expensive functions of many key physical input parameters. We use output from the \texttt{AMBER} suite of simulations \citep{Trac2022}, which models the epoch of reionization---the period during which radiation from the first galaxies ionised the hydrogen filling the early universe---and returns a scalar summary statistic $\tau$, the optical depth. This observable depends on a large set of parameters that the astrophysical community wishes to constrain \citep{zaroubi2012epoch}, spanning both the background cosmology (matter and baryon densities, the expansion rate, and the amplitude and tilt of primordial fluctuations) and the shape of the reionization history itself (when it occurred, how long it lasted, and how asymmetric it was). 
Because downstream parameter-inference pipelines require large numbers of evaluations, such simulators are commonly replaced by fast surrogates. Neural surrogates are accurate but do not expose how the output depends on the inputs; a symbolic surrogate is fast, differentiable, and interpretable, but requires searching a large expression space. The dataset comprises 819 training and 206 held-out simulation runs over 8 input parameters, with no known analytic form for the mapping.}

\corrr{\textbf{Input standardisation.} On the Feynman benchmark, input variables are on comparable numerical scales by construction. The physical parameters here are not: they span several orders of magnitude and heterogeneous units. This affects detection substantially---with raw inputs our detector reports no separability, while standardised inputs decompose. We therefore apply per-column standardisation before detection, and record it as a prerequisite for applying the method outside pre-normalised benchmarks.}

\corrr{Detection is performed on standardised inputs, while the downstream search operates on raw variables so that the recovered expression remains in physical units. This substitution is valid because additive separability is invariant under per-variable affine transforms: if $y = g(x_i) + h(x_{\setminus i})$ holds for standardised $x_i = (\tilde x_i - \mu_i)/\sigma_i$, then $y = \tilde g(\tilde x_i) + h(x_{\setminus i})$ with $\tilde g(\tilde x_i) \equiv g\big((\tilde x_i - \mu_i)/\sigma_i\big)$. The variable partition passed to the search is unchanged; only the functional form of the isolated term is reparameterised.}

\corrr{\textbf{Result.} Structure discovery returns an additive decomposition separating $\sigma_8$ and $n_s$ from the remaining six parameters. Using this as a soft prior for our RL-based search recovers, at length 9,}
\begin{equation}
    \tau \;\approx\; -0.0208 \;+\; 0.3102\,\Omega_b\, h\, z_\mathrm{mid}\,,
    \label{eq:cosmo-tau}
\end{equation}
\corrr{with $R^2_\mathrm{test} = 0.964$ and no train/test gap.}

\corrr{To isolate the contribution of the structural prior, we ran the identical pipeline with structure discovery disabled, to convergence. The unconstrained search reaches a comparable $R^2 = 0.955$, but using an 83-node expression---roughly nine times larger---and does not improve on it with further search. On this problem the structural prior therefore contributes compactness rather than fit quality: unguided search attains similar accuracy given sufficient budget, though not in a form that remains readable.}

\corrr{We note one further observation. The recovered expression contains a multiplicative combination, $\Omega_b h\, z_\mathrm{mid}$, that our additive detector could not have proposed, since it lies within the unconstrained six-variable sub-function. A partial, purely additive decomposition was therefore sufficient to assist the search without preventing it from recovering finer structure that the detector had missed.}

\corrr{\textbf{Limitations.} This case study is a demonstration rather than a validation. The $\sigma_8$ and $n_s$ terms isolated by the detector carry near-zero mutual information with $\tau$, so these particular splits are plausibly trivial rather than physically meaningful: a variable with negligible influence on the target satisfies an additive-separability test almost by construction. What this study establishes is therefore limited---that the pipeline runs end-to-end on real scientific data with no ground-truth formula, and that the structural prior yields an order-of-magnitude reduction in expression size at comparable accuracy.}

\end{document}